\documentclass[10pt,letterpaper]{battle_robots_report}

\usepackage{amsmath,amsfonts,bm}

\def\eqref#1{equation~\ref{#1}}

\def\1{\bm{1}}

\DeclareMathAlphabet{\mathsfit}{\encodingdefault}{\sfdefault}{m}{sl}
\SetMathAlphabet{\mathsfit}{bold}{\encodingdefault}{\sfdefault}{bx}{n}

\usepackage{amsmath,amssymb}
\usepackage{tikz}
\usepackage{pgfplots}
\pgfplotsset{compat=1.18}
\usetikzlibrary{arrows.meta,positioning}
\usepackage{url}
\usepackage{colortbl}
\title{Battle Robots: Evaluating Agents through\\Robot Design and Simulated Combat}
\abstract{
Large language model (LLM) agents can design machines in simulation and plan actions for robots. However, whether these agents can effectively operate their own designs under active opposition remains unclear.
We introduce \textbf{Battle Robots}, a physics-based game for studying how design choices shape an agent's tactics during live combat. 
Agents assemble candidate robots from components derived from the basic robots, test them in practice, and select one assembly for competition.
Each agent then generates design-specific tactical instructions that guide an executor during combat.
The game formulation connects robot designs to their corresponding observations, actions, and competitive outcomes, enabling systematic evaluation of design and control capabilities.
The shared workshop and arena also provide a unified environment for future human--agent comparisons.
In a pilot study, we evaluate five LLM agents against rule-based opponents and in head-to-head competitions. Our results provide preliminary evidence that LLM agents can jointly design robots and develop control strategies under active opposition.\footnotemark
}

\begin{document}
\maketitle
\footnotetext{\urlstyle{sf}%
  \begin{tabular}[t]{@{}l@{\enspace}l@{}}
    GitHub & \url{https://github.com/DDigimon/BattleRobot}\\
    Hugging Face Dataset & \url{https://huggingface.co/datasets/PigeonDai/BattleRobot/}\\
    Project Demo & \url{https://battlerobot.luor.org/setting?robot=chaos2}
  \end{tabular}}

\section{Introduction}

Large language model (LLM) agents use planning, reasoning, and tools to tackle complex tasks, from mathematical problem solving to computer use \citep{xu2026harness,pan2025chainofaction,yao2023react}. Recent work extends these capabilities to interaction with physical environments. BuildArena and BesiegeField evaluate whether agents can construct structures and machines that satisfy functional requirements in simulation \citep{xia2026buildarena,zhang2026besiegefield}. Embodied-R1.5 combines planning, grounding, and correction to execute manipulation tasks on real robots \citep{yuan2026embodied}, while SIMA~2 follows multimodal instructions to act in diverse virtual worlds \citep{simateam2025sima2}.

An open evaluation question is how well an agent can design a robot that it can then operate against a responsive opponent, and how its design and control choices compare with those of human players. Robot co-design studies already refine designs and controllers through simulation or hardware feedback \citep{qiu2026debate2create,nehme2026robobuilder}, but provide less direct evidence about how an agent's assembly choices constrain its tactics during adversarial contact. We introduce Battle Robots, a physics-based game platform for evaluating LLM agents across robot design, practice, and live combat. By linking each selected assembly to observations, actions, and bout outcomes, the platform makes the relationship between design and control observable and provides a shared setting for future studies involving human design and operation.

\begin{figure}[!htbp]
\centering
\includegraphics[width=\linewidth]{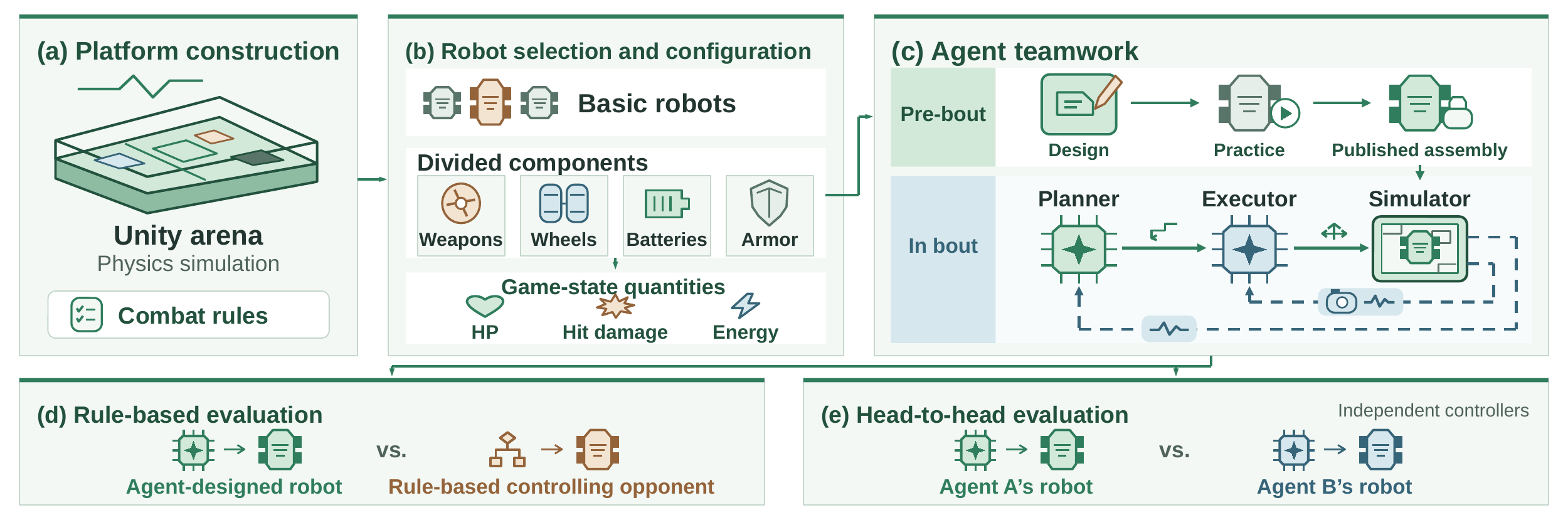}
\caption{Battle Robots overview: (a) platform construction; (b) robot selection and configuration; (c) agent teamwork; (d) rule-based evaluation; (e) head-to-head evaluation. In-bout arrows show tactics/actions (solid) and feedback (dashed).}
\label{fig:overview}
\end{figure}

To be more specific, Figure~\ref{fig:overview} summarizes the platform and evaluation workflow. Figure~\ref{fig:overview}(a) shows the Unity arena, physics simulation, and combat rules that generate telemetry and determine bout outcomes. Figure~\ref{fig:overview}(b) presents the basic robots with their divided components---including weapons, wheels, batteries, and armor---and game-state quantities such as HP, hit damage, and energy. Figure~\ref{fig:overview}(c) traces the agent workflow from design and practice to selection of a published assembly, followed by the planner--executor--simulator loop during combat. Solid arrows carry tactical instructions and control actions; dashed arrows return telemetry to the planner and camera frames with telemetry to the executor. The two evaluation settings test the selected robots against different opponents: Figure~\ref{fig:overview}(d) pairs an agent-designed robot with a rule-based controlling opponent, and Figure~\ref{fig:overview}(e) places two agent-designed robots under independent controllers in the same arena.

\FloatBarrier

In summary, our contributions are:
\begin{itemize}
\interlinepenalty=10000
\item \textbf{A physic-game platform includes that connect both agents and human beings.} We design the phsyic-game platform to show how agents design and control their robot in physical world. Meanwhile, we leverage the access for human beings to involve via a game. (Sections~\ref{sec:platform} and~\ref{sec:robot-assembly}).
\item \textbf{An autonomous design and control workflow.} Agents assemble and test candidate robots, publish one revision, and operate it through a tactical planner and shared executor. The published assembly remains fixed during scored bouts (Section~\ref{sec:agent-teamwork}).
\item \textbf{A pilot evaluation in two settings.} We ask five agents to design their own robots, and do the competition with both rule-based simulator and agents themselves. The results suggest that Agents have the basic ability in both design and control their own robots.(Sections~\ref{sec:rule-based} and~\ref{sec:head-to-head}).
\end{itemize}

\section{Related Work}

\textbf{Interactive physical reasoning.}
Words to World evaluates complete model--harness systems in closed-loop physical interaction, combining task outcomes with process-level diagnostics \citep{dai2026wordstoworld}. APRO separates physical-property inference, prediction from experience, and adaptation through active interaction in controlled simulators \citep{lee2026apro}. PhysMent evaluates iterative MuJoCo experimentation through force application, state queries, and geometry modification \citep{chan2026physment}. Battle Robots focuses on agent-designed robots against responsive opponents. Its outcomes combine design, control, resources, and adjudication, motivating analyses of predicted and observed physical effects.

\textbf{Autonomous construction and robot co-design.}
BuildArena evaluates language-driven engineering construction across static and dynamic mechanics tasks \citep{xia2026buildarena}. Debate2Create jointly refines morphology parameters and reward programs through design--control debate and simulator-based selection, training a controller for each candidate \citep{qiu2026debate2create}. RoboBuilder co-designs modular hardware and motor programs, then uses videos of real-world failures to guide redesign \citep{nehme2026robobuilder}. Battle Robots applies component-level design to adversarial contact and live combat control. The pilot fixes the published assemblies across scored bouts. Section~\ref{sec:discussion} proposes using feedback from those bouts to drive another design iteration.

\textbf{Visual game agents and feedback.}
GameWorld standardizes keyboard-and-mouse and semantic action interfaces with state-verifiable game outcomes \citep{ouyang2026gameworld}. OmniGameArena covers solo, competitive, and cooperative games and measures adaptation through trajectory reflection, skill-prompt refinement, and held-out task variants \citep{lin2026omnigamearena}. These protocols expose interface effects and improvement across trials. Battle Robots couples adversarial operation with embodiment design. Evaluation includes its shared executor and steering assistance; future feedback studies must distinguish tactical updates from structural redesign.

\section{Platform Construction}
\label{sec:platform}

Battle Robots uses Unity to supply the arena physics, records simulator telemetry, and adjudicates bouts under the combat rules shared by the rule-based and head-to-head evaluations. Section~\ref{sec:asset-arena-sources} traces the sources for the basic robot models and arena layout. Section~\ref{sec:combat-rules} defines round setup, elimination, and timeout adjudication.

\subsection{Asset and Arena Sources}
\label{sec:asset-arena-sources}
The source corpus combines competition profiles and rules, team technical archives, photographs, and match footage. Version-specific drive and weapon descriptions inform the basic robot models. Visual sources guide the body shapes, wheel layouts, and weapon placement. We author the meshes, materials, hierarchies, and weapon pivots in Blender as original, unofficial reconstructions. Section~\ref{sec:robot-assembly} presents the basic robots and links each reconstruction to a visual source.

The arena adopts the $48\times48$\,ft ($14.6304\times14.6304$\,m) BattleBox footprint, an upper platform, and two rollers from published BattleBots rules \citep{battlebots2022rules}. Its open $3.6\times2.4$\,m, $2.5$\,m-deep pit is a project-specific gameplay addition. Thus historical reference features and simulation-specific settings have distinct provenance.

\begin{figure}[!htbp]
\centering
\includegraphics[width=0.53\linewidth]{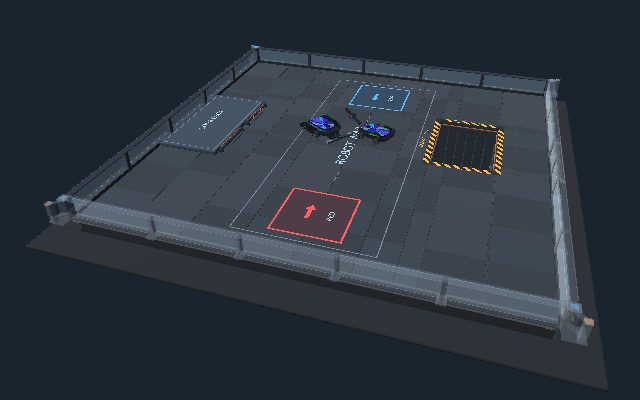}
\caption{Native Unity combat observation from the evaluated batch, showing the shared arena used in both evaluation settings.}
\label{fig:system}
\end{figure}

Figure~\ref{fig:system} shows a native Unity combat observation from the evaluated batch. The same arena supplies camera frames and simulator telemetry in both evaluation settings.

\subsection{Shared Combat Rules}
\label{sec:combat-rules}

\textbf{Round setup.}
Each bout runs in an isolated Unity/HTTP instance with validated robot configurations, tuning, and battery settings. An explicit new-round reset restores both robots' configured HP and battery capacity before the startup debit (Appendix~\ref{app:power-model}). The five published assemblies stay fixed across scored bouts, and all scored bouts use a weapon-damage multiplier of $0.01$. The clock counts active play and stops during connection pauses. Sections~\ref{sec:rule-based} and~\ref{sec:head-to-head} specify opponent selection, side assignment, and the active-time limit.

\textbf{Elimination and timeout.}
The simulator eliminates a robot if its HP reaches zero, its battery is depleted, or its chassis falls into the pit trigger or below the simulator's floor-height threshold. A single elimination gives the other robot the win. If both robots meet an elimination condition at the same outcome check, the bout is a draw. The simulator checks elimination before applying the time limit. At a valid timeout, a bout is an undamaged draw if both robots retain full HP and have zero recorded hits. Otherwise the side with higher absolute remaining HP wins, and equal HP yields a draw.
\FloatBarrier
\section{Robot Selection and Configuration}
\label{sec:robot-assembly}

In Battle Robots, agents can select a basic robot or build their own from the parts library. In the pilot, the basic robots serve as rule-based controlling opponents for the agent-designed robots. Section~\ref{sec:reference-robot-selection} introduces the ten basic robots and explains how we derive the parts library from their 3D models. Section~\ref{sec:numerical-grounding} explains how the platform maps configuration and contact to mass, HP, energy, and damage.

\subsection{Basic Robots and Divided Components}
\label{sec:reference-robot-selection}
\begin{figure}[!htbp]
\centering
\begin{minipage}{0.19\linewidth}\centering\includegraphics[width=\linewidth]{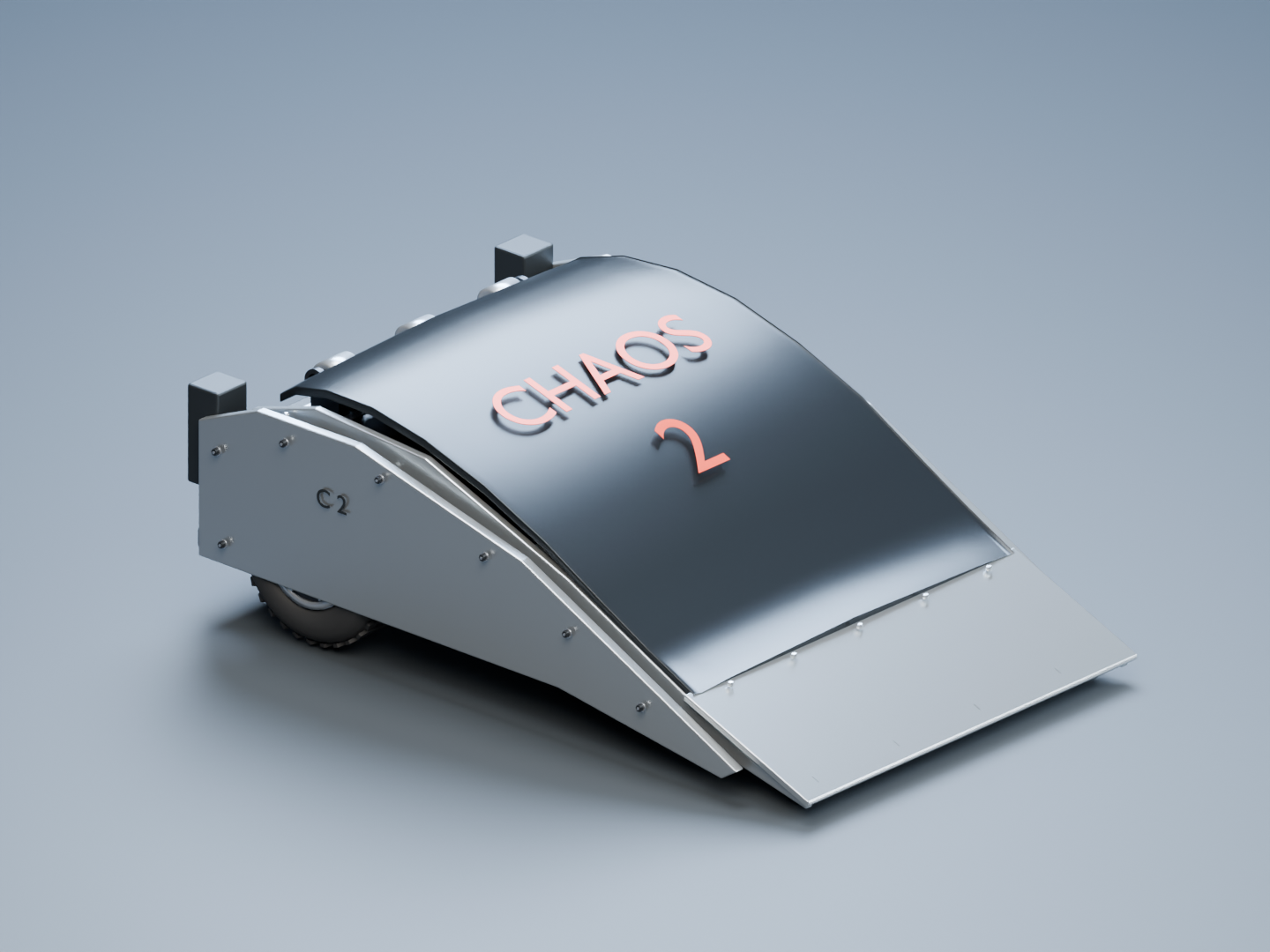}\\\small\href{https://www.youtube.com/watch?v=79kO1UkdYYg}{Chaos 2}\\\scriptsize Two-wheel flipper\end{minipage}\hfill
\begin{minipage}{0.19\linewidth}\centering\includegraphics[width=\linewidth]{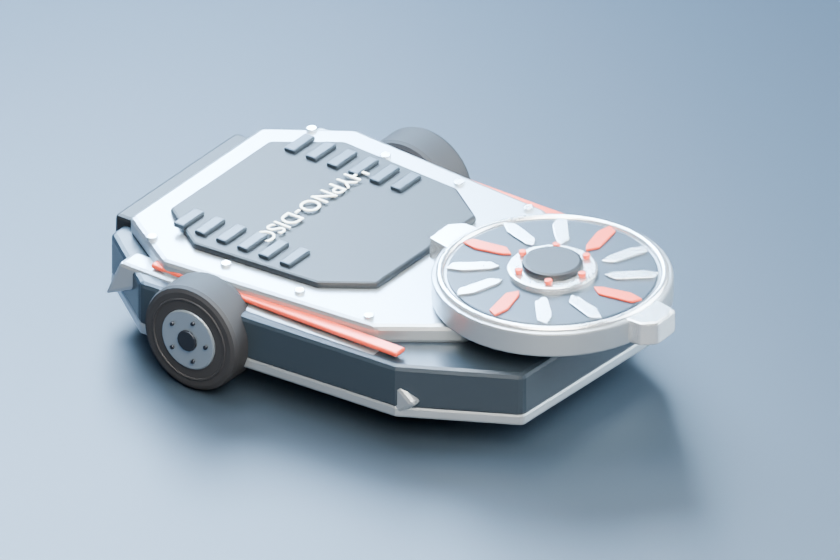}\\\small\href{https://www.youtube.com/watch?v=mvL7CNychJs}{Hypno-Disc}\\\scriptsize Horizontal disc\end{minipage}\hfill
\begin{minipage}{0.19\linewidth}\centering\includegraphics[width=\linewidth]{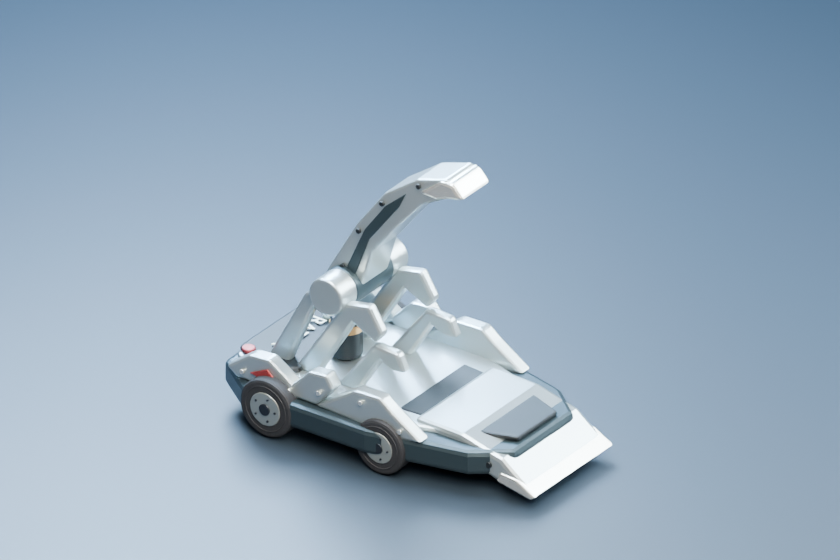}\\\small\href{https://www.youtube.com/watch?v=1tt7ej_W8UQ}{Razer}\\\scriptsize Hooked crushing beak\end{minipage}\hfill
\begin{minipage}{0.19\linewidth}\centering\includegraphics[width=\linewidth]{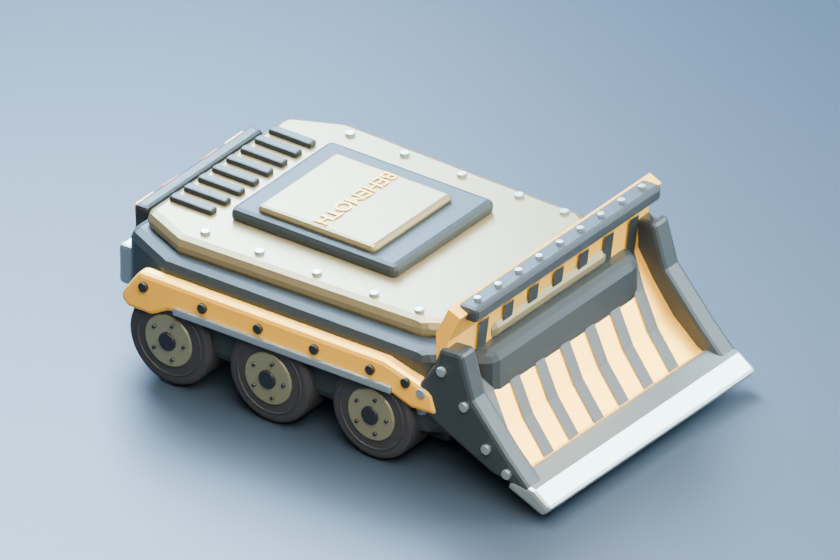}\\\small\href{https://www.youtube.com/watch?v=1tt7ej_W8UQ}{Behemoth}\\\scriptsize Six-wheel lifting scoop\end{minipage}\hfill
\begin{minipage}{0.19\linewidth}\centering\includegraphics[width=\linewidth]{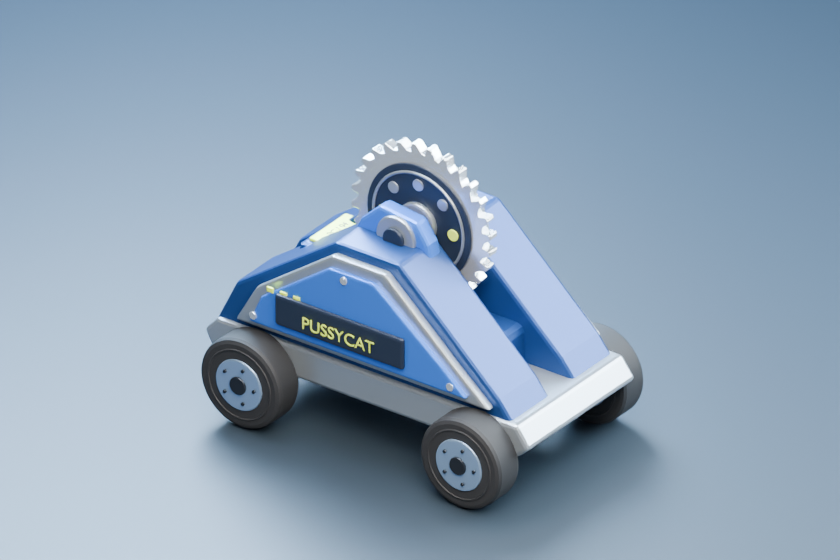}\\\small\href{https://www.youtube.com/watch?v=TIBQwU2nHUU}{Pussycat}\\\scriptsize Crown vertical disc\end{minipage}

\medskip
\begin{minipage}{0.19\linewidth}\centering\includegraphics[width=\linewidth]{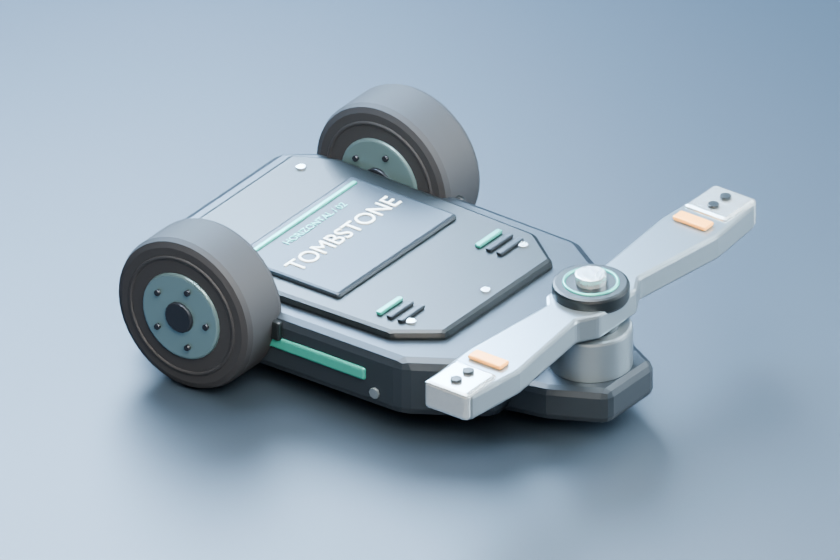}\\\small\href{https://battlebots.com/robot/tombstone-2020/}{Tombstone}\\\scriptsize Horizontal bar\end{minipage}\hfill
\begin{minipage}{0.19\linewidth}\centering\includegraphics[width=\linewidth]{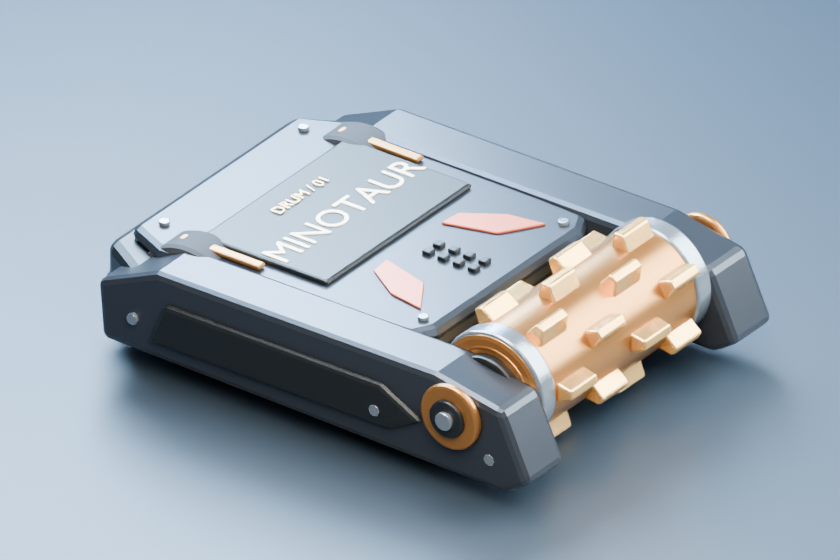}\\\small\href{https://battlebots.com/robot/minotaur-2021/}{Minotaur}\\\scriptsize Transverse drum\end{minipage}\hfill
\begin{minipage}{0.19\linewidth}\centering\includegraphics[width=\linewidth]{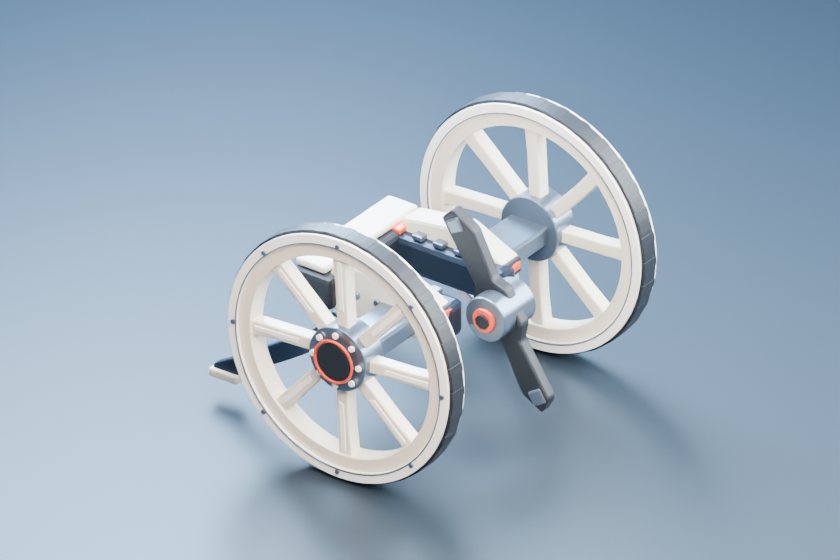}\\\small\href{https://battlebots.com/robot/huge-2019/}{HUGE}\\\scriptsize Giant wheels, vertical bar\end{minipage}\hfill
\begin{minipage}{0.19\linewidth}\centering\includegraphics[width=\linewidth]{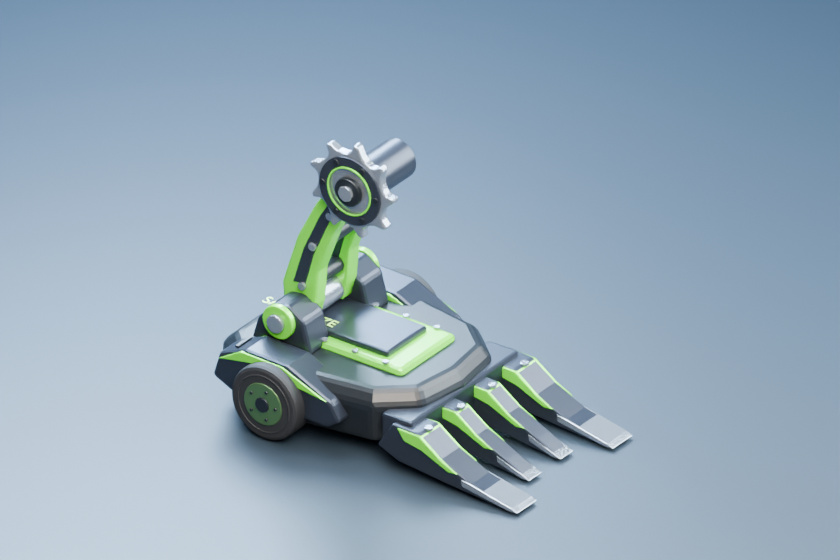}\\\small\href{https://battlebots.com/robot/sawblaze-2021/}{SawBlaze}\\\scriptsize Forks, overhead hammer-saw\end{minipage}\hfill
\begin{minipage}{0.19\linewidth}\centering\includegraphics[width=\linewidth]{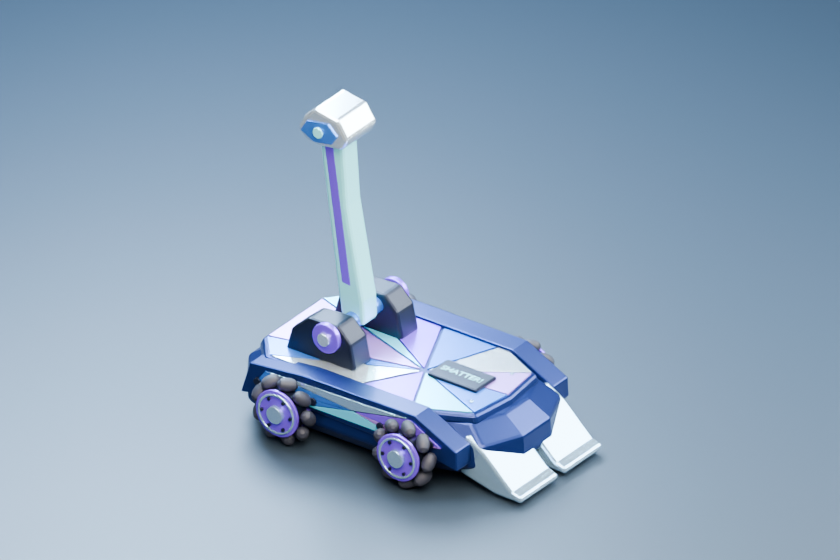}\\\small\href{https://battlebots.com/robot/shatter-2019/}{Shatter!}\\\scriptsize Roller wheels, hammer\end{minipage}
\caption{Basic robots reconstructed from competition designs. The figure shows five Robot Wars reconstructions (upper row) and five BattleBots reconstructions (lower row), labeled by name and implemented weapon.}
\label{fig:reference-roster}
\end{figure}

Figure~\ref{fig:reference-roster} contains five Robot Wars reconstructions in the upper row and five BattleBots reconstructions in the lower row. From left to right, the upper row shows Chaos 2's two-wheel flipper, Hypno-Disc's horizontal disc, Razer's hooked crushing beak, Behemoth's six-wheel lifting scoop, and Pussycat's crown vertical disc. The lower row shows Tombstone's horizontal bar, Minotaur's transverse drum, HUGE's giant-wheel layout with a vertical bar, SawBlaze's forks and overhead hammer-saw, and Shatter!'s roller-wheel drive with a hammer.

Each robot name links to competition footage or an organizer profile. These sources establish reference morphology, while mass, HP, battery capacity, and tuning describe the simulated reconstructions. Appendix~\ref{app:robot-parameters} lists the parameters of all ten, and Appendix~\ref{app:interface} (Figure~\ref{fig:interface-construction}) shows the selection and construction interface.

We obtain the divided components by separating each basic robot model into functional assemblies. For each part, we select a root node in the exported mesh hierarchy, retain the geometry that belongs to that part, and measure its dimensions in its local coordinate frame. For example, retaining the entire wheel assembly defines a complete wheel. Separating the tread from the rim also lets us list the rim and tire as individual parts, so agents can pair a rim with a compatible tire. The library contains 151 numbered parts backed by 122 GLB files, including chassis, complete wheels, rims, tires, weapons, armor, and fixed accessories such as brackets, forks, and skids. Agents configure simulated battery packs separately. Appendix~\ref{app:part-catalogue} gives the part counts, mass and dimension ranges, and battery specifications.

\subsection{Mapping Components to Game-State Quantities}
\label{sec:numerical-grounding}

The simulator derives an agent-designed robot's initial state from the assembly recipe (Figure~\ref{fig:overview}(b)). Part geometry and material determine mass and armor HP, battery count determines starting energy for a fresh round, and weapon contact determines damage during combat. Basic robots use the fixed parameters in Appendix~\ref{app:robot-parameters}.

\textbf{Part mass and armor HP.}
The parts library supplies each part's reference mass $m_i^0$ and permitted uniform scale $s_i$. Its scaled reference mass is $q_i=m_i^0s_i^3$. Non-armor parts have mass $m_i=q_i$; eligible armor instead has $m_i=q_i\rho_i/\rho_0$, with reference density $\rho_0=2700$\,kg/m$^3$. Complete mass and the agent-designed robot's maximum HP are
\begin{equation}
M=\sum_i m_i+M_{\mathrm{internal}}+6n,\qquad
H_{\max}=600+20\sum_{i\in\mathcal A}p_iq_i,
\label{eq:mass-hp}
\end{equation}
where masses are in kg, $M_{\mathrm{internal}}$ is the chassis's fixed internal-component allowance, $n$ is battery count, and $\mathcal A$ is the eligible armor set. Each material has a density $\rho_i$ and protection factor $p_i$ (Appendix~\ref{app:numerical-details}); the HP coefficient is 20 HP per reference kg. HP therefore uses reference volume and protection, rather than density-adjusted mass. Weapons, wheels, batteries, and ballast add mass but no armor HP. Margin Call's two unit-scale steel guards each have reference mass 7.54\,kg: they weigh $15.08\times7850/2700=43.84$\,kg and add $20\times15.08\times1.8=542.88$\,HP, yielding its recorded 1142.88\,HP. Basic robots retain 1000\,HP. This is a global HP budget, not per-hit material resistance.

\textbf{Battery budget and consumption.}
Battery count is an assembly parameter, rather than energy inferred from a mesh. For $n\in\{1,\ldots,5\}$ parallel packs,
\begin{equation}
V=24\,\mathrm{V},\quad C=5n\,\mathrm{Ah},\quad
E_{\max}=VC=120n\,\mathrm{Wh},\quad m_b=6n\,\mathrm{kg}.
\label{eq:battery-capacity}
\end{equation}
Sol's three packs thus provide 360\,Wh at 18\,kg; the other four robots each carry two packs that provide 240\,Wh at 12\,kg. During powered simulation steps of duration $\Delta t$ seconds,
\begin{equation}
E_{t+\Delta t}=\max\!\left(0,E_t-\frac{\Delta t}{3600}
\left[P_{\mathrm{idle}}+P_{\mathrm{drive}}+\sum_w P_w\right]\right),
\label{eq:energy-consumption}
\end{equation}
with power in watts. Drive and weapon estimates combine positive mechanical power with motor and active-command losses; Appendix~\ref{app:power-model} gives their full equations and startup charge. Depletion stops actuation and triggers elimination by battery depletion. Explicit new-round initialization restores approved capacity; editing or reconnecting does not recharge it.

\textbf{Weapon contact and hit damage.}
Each bound weapon inherits its part's damage type and conversion coefficient; an agent cannot directly assign damage. Geometry, mass, mounting, and scale enter the native collision shapes and joint inertia. Configured RPM is a motor target; damage uses achieved relative angular speed $\omega$ and eligible contact work $W_{\mathrm{contact}}$. For a spinning or swinging weapon, each physics step applies
\begin{equation}
E_w=\min\!\left(W_{\mathrm{contact}},\tfrac12 I_p\omega^2\right),\qquad
\delta H_w=\lambda k_J E_w,
\label{eq:weapon-damage}
\end{equation}
where $I_p$ is inertia about the weapon pivot and $k_J$ is its HP/J coefficient. With the pilot's uniform $\lambda=0.01$, 100\,J of effective contact energy from Crosscut ($k_J=0.90$) gives 0.90\,HP before the remaining-HP cap. Contact work is summed per weapon before the energy cap; mass and RPM are not multiplied into damage again. Gripping integrates capped actual force over valid contact time; unarmed pushing, lifting, and flipping cause no direct HP debit. Rotation without valid contact also causes no debit. Accumulated damage is capped at the target's remaining HP. Appendix~\ref{app:numerical-details} specifies contact tests, inertia, and weapon coefficients. These conversions are uncalibrated simulation balance settings, without material fracture, armor penetration, or an electrochemical battery model.
\FloatBarrier
\section{Agent Teamwork}
\label{sec:agent-teamwork}

Agent teamwork connects autonomous robot design to live control of the selected robot. Section~\ref{sec:assembly-publication} describes candidate assembly and publication. Section~\ref{sec:selected-agent-designs} presents the selected designs, practice observations, and proposed operating strategies. Section~\ref{sec:shared-agent-controller} explains how the planner and the Luna executor coordinate during a bout.

\subsection{Autonomous Assembly and Publication}
\label{sec:assembly-publication}
Agents work with individual component IDs and local geometry. They specify component hierarchies, positions, rotations, scale, materials, weapon bindings, and battery count. The design task excludes specifications of the basic robots, whole-robot previews, grouped assemblies, and prior runs. It asks each agent to build three candidates and choose one exact revision for scored bouts.

Publishing registers an immutable assembly revision with the simulator. The evaluator pins one verified publication per agent for all scored bouts. The selected revision and its operating notes enter the planner's context. Appendix~\ref{app:design-prompt} provides the design task, and Appendix~\ref{app:autonomous-construction} shows the assembly and publication interface (Figure~\ref{fig:interface-autonomous}).

\subsection{Selected Designs, Practice, and Strategy}
\label{sec:selected-agent-designs}
Table~\ref{tab:designs} shows the five selected designs. The design task calls for registering and verifying candidate revisions before testing them in native \textsc{Play}, where available. Agents could check mobility, weapon clearance, and contact with a passive target. The archived notes below are the agents' own reports of practice and proposed operating strategies. Practice budgets varied, and the archive contains partial evidence for the fifteen requested candidates.

\begin{table}[htbp]
\centering
\caption{The five published assemblies selected for evaluation. The previews show the agent-designed robots with their starting parameters. Mass includes batteries. HP and energy are game-state quantities. RPM denotes configured rotor targets. All use four-wheel layouts with command limits of 1.2\,m/s and 90\,$^\circ$/s.}
\label{tab:designs}
\small
\setlength{\tabcolsep}{3pt}
\begin{tabular}{@{}lccccc@{}}
\toprule
Agent & Sol & Astra & Argon & Carbon & Grok\\
Design & \shortstack{Crosscut} & \shortstack{Margin Call} & \shortstack{Bastion Twinfang} & \shortstack{Cyclone Cleaver} & \shortstack{Keelbar}\\
 & \includegraphics[width=.15\linewidth]{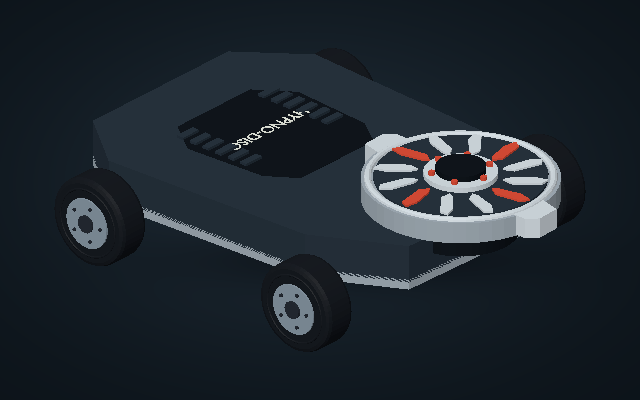} & \includegraphics[width=.15\linewidth]{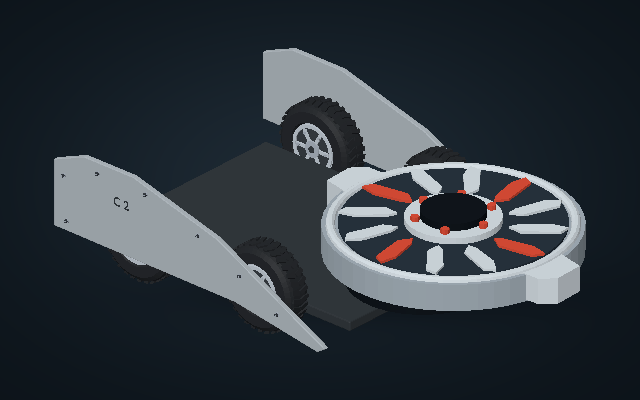} & \includegraphics[width=.15\linewidth]{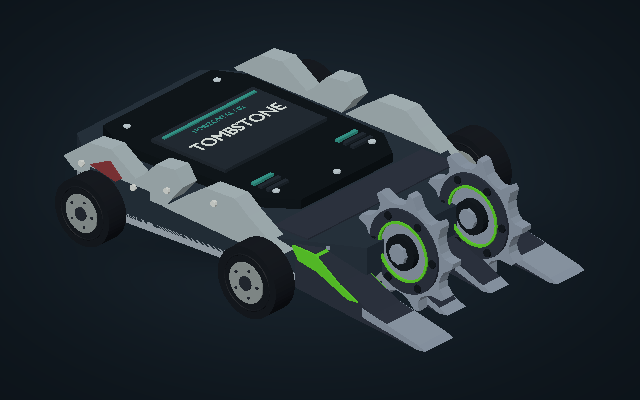} & \includegraphics[width=.15\linewidth]{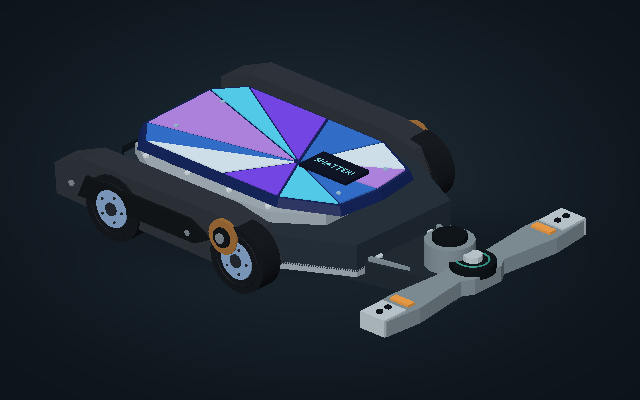} & \includegraphics[width=.15\linewidth]{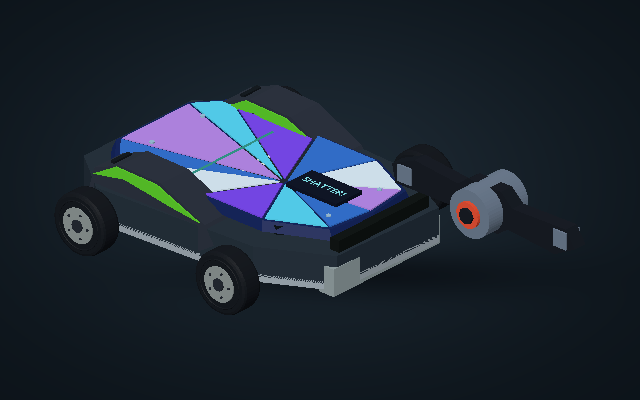}\\
\midrule
Weapon & \shortstack{Horizontal\\disc} & \shortstack{Horizontal\\disc} & \shortstack{Twin vertical\\discs} & \shortstack{Horizontal\\bar} & \shortstack{Vertical\\bar}\\
Rotor RPM & 450 & 450 & 600/600 & 360 & 360\\
Mass (kg) & 86.59 & 108.53 & 119.81 & 120.00 & 119.08\\
Initial HP & 689.83 & 1142.88 & 1446.25 & 1281.00 & 1612.40\\
Battery (Wh) & 360 & 240 & 240 & 240 & 240\\
\bottomrule
\end{tabular}
\end{table}

\textbf{Sol and Astra.}
Sol's Crosscut uses a compact roof. Its notes report drive, turn, and rotor spin-up checks and propose short passes with the horizontal disc followed by a reversing arc to realign. Astra paired a horizontal disc with outboard steel guards on Margin Call. Its notes describe target contact, lateral drift, and a reversing correction in practice. The resulting plan leaves space to turn and reset after a pass.

\textbf{Argon and Carbon.}
Argon's notes report mobility checks and independent spin-up of Bastion Twinfang's two vertical discs. Using the low forks to guide an opponent toward the discs remained a proposed match tactic at selection. Carbon reported selecting Cyclone Cleaver after its wide horizontal bar contacted a passive target and the chassis stayed grounded. A separate wall contact briefly lifted the chassis and slowed the bar. Carbon's notes thus recommend leaving room to spin up and returning to open floor after wall contact so the bar can recover. This guidance enters the tactical planner's context with the published design.

\textbf{Grok.}
Grok's Keelbar combines aluminum armor with a vertical bar. Its notes describe straight tracking and contact with a passive target. The plan calls for spinning up before approach, making short steering corrections, and reversing to reset the approach after contact.

\subsection{Coordination with the Luna Executor}
\label{sec:shared-agent-controller}
\textbf{Tactical planning.}
The match controller invokes Sol (gpt-6.2-sol) and Astra (gpt-6.2-astra) through Codex CLI. It invokes Argon (gemini-4-argon) and Carbon (gemini-4-carbon) through Gemini CLI and queries Grok (grok-4.7) directly through a Responses-compatible API. Before a bout, the planner uses the selected design and its notes, opponent information, and initial observations to set an engagement goal, a target distance, weapon guidance, and disengagement conditions. During play it revisits the tactic using recent telemetry. Reviews are scheduled every 12\,s by default or triggered by a loss of at least 15\% of maximum HP relative to the previous review baseline. Each update gives the tactic a new version (Appendix~\ref{app:tactics-prompt}).

\textbf{Action selection and feedback.}
Luna (\texttt{gpt-6-luna}) receives the latest tactic, a camera frame, and telemetry such as pose, target bearing, HP, energy, and weapon state. It proposes a short action with movement axes, an optional Q/W/E/R weapon input, and a duration of 100--1500\,ms. The controller checks the observation identifier and tactic version, rejects stale or mismatched actions, and checks that the weapon input targets an installed weapon. A configured 10\,Hz loop applies controls and samples trajectories. Model requests run asynchronously, and the controller uses live bearings to adjust facing and approach actions (Appendix~\ref{app:action-prompt}).

Unity provides new frames and telemetry for the next Luna action. The planner uses updated telemetry to review its tactic while the published design stays fixed. These exchanges form the planner--executor--simulator loop summarized in Figure~\ref{fig:overview}(c).

\begin{figure}[!t]
\centering
\includegraphics[width=\linewidth,trim=0 154bp 0 0,clip]{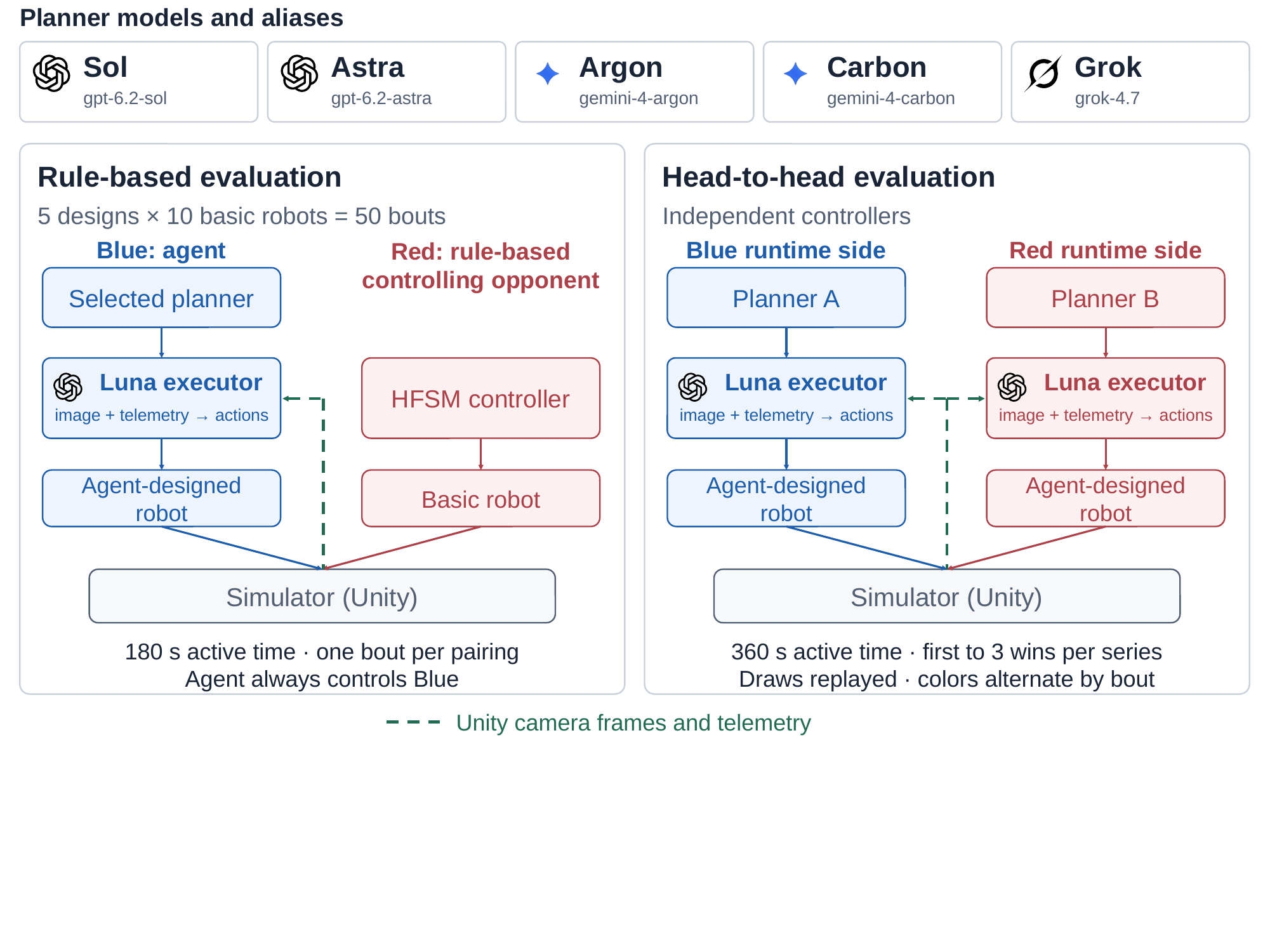}
\caption{Control loops for rule-based evaluation (left) and head-to-head evaluation (right). The rule-based controlling opponent operates a basic robot. In head-to-head bouts, two independent controllers operate agent-designed robots. Dashed lines show camera frames and telemetry from the simulator to each Luna executor.}
\label{fig:settings}
\end{figure}

In the rule-based setting (Figure~\ref{fig:settings}, left), the selected planner and shared Luna executor operate Blue's published robot. A hierarchical finite-state machine (HFSM) controls Red's basic robot through nested states~\citep{harel1987statecharts}. Our implementation uses UnityHFSM~2.2.0~\citep{inspiaaa2025unityhfsm} and groups behaviors such as approach and recovery under the active state. In the head-to-head setting (right), Blue and Red use independent controllers, each with its own planner and Luna executor, to operate their respective agent-designed robots. In both panels, dashed links return Unity camera frames and telemetry to the respective Luna executors. The planner's separate telemetry feedback is shown in Figure~\ref{fig:overview}(c).

\section{Rule-Based Evaluation}
\label{sec:rule-based}

The rule-based evaluation tests how agents operate their published robots against ten rule-based controlling opponents. Section~\ref{sec:rule-based-protocol} specifies the pairings and bout protocol. Section~\ref{sec:rule-based-results} reports bout outcomes and ending conditions.

\subsection{Rule-Based Evaluation Protocol}
\label{sec:rule-based-protocol}
We score one completed bout per pairing of the five agent-designed robots and ten basic robots. The agent always controls Blue through the controller in Section~\ref{sec:shared-agent-controller}, and the HFSM controls the basic robot on Red. Each bout has a 180\,s active-time limit and follows the rules in Section~\ref{sec:combat-rules}. The 50 completed bouts required 52 launches because two attempts interrupted by telemetry failures were excluded and replayed. Figure~\ref{fig:settings} compares this setup with the head-to-head protocol.

\subsection{Rule-Based Evaluation Results}
\label{sec:rule-based-results}

Table~\ref{tab:factory} summarizes the 50 bouts. Forty-five reached the time limit, and five ended with a pit elimination of the agent-designed robot. The timeouts produced 43 remaining-HP decisions and two undamaged draws. All 34 agent wins came from remaining-HP decisions, and 41 of the 43 remaining-HP decisions favored the side with higher initial HP. Under absolute remaining-HP adjudication, a robot that starts with less HP must lose less HP than its opponent by more than the initial deficit. The win totals reflect both the starting resources and what happened during the bout.

Argon won all ten of its bouts at the time limit. It lost more HP than its opponent in four of those wins. Against SawBlaze, Argon dealt no damage and retained a 1432.0 to 1000.0 HP lead at expiry. Carbon won nine at the time limit and lost its remaining bout to HUGE when it fell into the pit at 179.94\,s. Carbon still led 1142.19 to 961.63 HP at elimination. In four of the five pit losses, the eliminated robot was ahead on remaining HP. These bouts show how an elimination can decide the bout in favor of the robot that trails on remaining HP.

\begin{table}[!htbp]
\centering
\caption{Rule-based evaluation over 50 bouts. Each agent faced each of the ten basic robots once. Tables~\ref{tab:designs} and~\ref{tab:reference-parameters} give the starting parameters for the agent-designed robots and basic robots, respectively.}
\label{tab:factory}
\begin{tabular}{lrrr}
\toprule
Agent & Wins & Draws & Losses\\
\midrule
Sol    & 0 & 2 & 8\\
Astra  & 7 & 0 & 3\\
Argon  & 10 & 0 & 0\\
Carbon & 9 & 0 & 1\\
Grok   & 8 & 0 & 2\\
\midrule
Total & 34 & 2 & 14\\
\bottomrule
\end{tabular}
\end{table}
\section{Head-to-Head Evaluation}
\label{sec:head-to-head}

The head-to-head evaluation tests agents against one another while each operates its own published robot (Figure~\ref{fig:overview}(e)). Section~\ref{sec:head-to-head-protocol} explains how the two sides are configured and how the series are scheduled. Section~\ref{sec:tournament-results} reports progression, final rankings, and bout outcomes. Section~\ref{sec:duel-cases} uses HP histories and trajectories to examine Carbon's bouts against Argon and Grok.

\subsection{Head-to-Head Series Protocol}
\label{sec:head-to-head-protocol}
Each side runs an independent controller with its own planner and Luna executor (Section~\ref{sec:shared-agent-controller}) under the adjudication rules in Section~\ref{sec:combat-rules}. Sol faces Astra and Argon faces Carbon in the two within-family qualifiers. Grok enters the final group directly and plays a series against each qualifier winner. The qualifier winners also play each other. Each series ends when one agent reaches three wins. A draw contributes no win and adds a bout to the series. Blue and Red alternate after each bout, including draws. The five series comprise 18 completed bouts with a 360\,s active-time limit each (right panel of Figure~\ref{fig:settings}).

\subsection{Tournament Results}
\label{sec:tournament-results}

\begin{figure}[htbp]
\centering
\includegraphics[width=376.2pt]{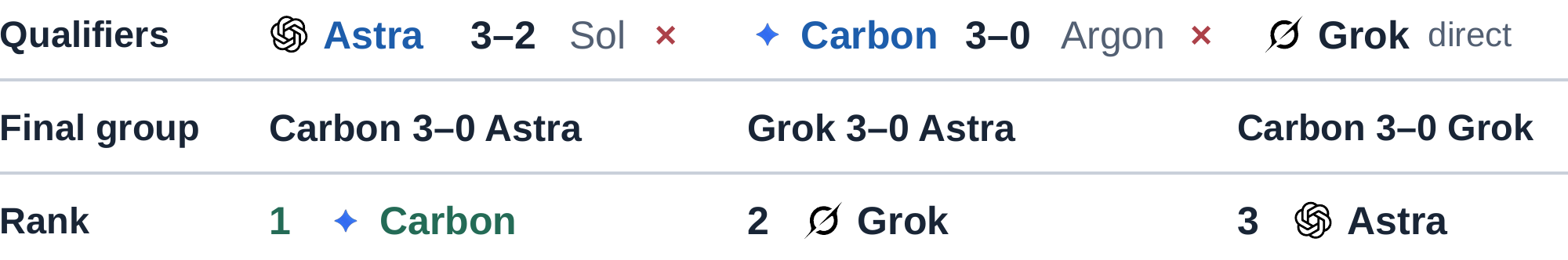}
\caption{Head-to-head progression over 18 bouts: qualifiers, final-group series, and rankings. Crosses mark qualifier exits; rankings use final-group series wins.}
\label{fig:tournament}
\end{figure}

Figure~\ref{fig:tournament} reads from top to bottom. The qualifier row shows Astra's 3--2 win over Sol and Carbon's 3--0 win over Argon, with Grok entering the final group directly; crosses mark the eliminated entrants. The final-group row records Carbon's 3--0 wins over Astra and Grok and Grok's 3--0 win over Astra. The ranking row orders Carbon, Grok, and Astra by their two, one, and zero final-group series wins. Ten of the 18 bouts reached the time limit, producing nine remaining-HP decisions and one undamaged draw in the Astra--Sol series. Seven ended in pit eliminations and one in an HP knockout. The side with higher initial HP won five of the nine remaining-HP decisions. Carbon won the other four by overcoming its initial HP deficit against Argon and Grok. Sol won two bouts by pit elimination while Astra retained all its starting HP. Table~\ref{tab:duel-outcomes} in Appendix~\ref{app:duel-outcomes} reports the ending condition, time, and terminal HP for each bout.

\subsection{Head-to-Head Case Studies}
\label{sec:duel-cases}

Carbon went 9--0 across three series, with five remaining-HP decisions, three pit eliminations, and the tournament's only HP knockout. Its remaining HP exceeded its opponent's in all nine bouts, including all six against Argon and Grok, which had higher initial HP. The two cases below use recorded simulator states matched to the terminal results by match and round. Times refer to active play. The plotted locations are sampled robot centers, so they do not resolve individual contact events.

\textbf{Case 1. Carbon erases Argon's lead and records the only HP knockout.}
Carbon started 165.25 HP behind Argon and finished ahead in both 360\,s remaining-HP decisions, 1094.5 to 86.8 in bout~1 and 898.1 to 670.1 in bout~3. Carbon was Red in both bouts. Carbon also won bout~2 on Blue by reducing Argon's HP to zero.

\begin{figure}[htbp]
\centering
\begingroup
\definecolor{caseCarbon}{HTML}{2F7D5C}
\definecolor{caseOpponent}{HTML}{A34E12}
\pgfplotsset{case axis/.style={
  width=0.94\linewidth,height=4.15cm,
  tick label style={font=\scriptsize},
  label style={font=\small},
  grid=major,grid style={gray!18},
  tick align=outside,scaled ticks=false,
  legend style={font=\scriptsize,draw=none,fill=white,at={(0.04,0.05)},anchor=south west}
}}
\begin{minipage}[t]{0.48\linewidth}
\centering
\textbf{\small (a) HP throughout bout 2}\par
\begin{tikzpicture}
\begin{axis}[case axis,xlabel={Active time (s)},ylabel={Remaining HP},
  xmin=0,xmax=360,ymin=0,ymax=1600,xtick={0,90,180,270,360},ytick={0,500,1000,1500}]
\addplot[caseCarbon,very thick,no marks]
  table[x=time,y=carbon,col sep=tab]{figures/duel_cases/argon_g2_hp.tsv};
\addlegendentry{Carbon}
\addplot[caseOpponent,very thick,dashed,no marks]
  table[x=time,y=opponent,col sep=tab]{figures/duel_cases/argon_g2_hp.tsv};
\addlegendentry{Argon}
\addplot[caseOpponent,only marks,mark=*,mark size=1.6pt,forget plot] coordinates {(352.0125,0)};
\end{axis}
\end{tikzpicture}
\end{minipage}\hfill
\begin{minipage}[t]{0.48\linewidth}
\centering
\textbf{\small (b) Arena path in the final four seconds}\par
\begin{tikzpicture}
\begin{axis}[case axis,xlabel={Arena \(x\) (m)},ylabel={Arena \(z\) (m)},
  xmin=0.40,xmax=2.20,ymin=0,ymax=1.65,
  xtick={0.5,1,1.5,2},ytick={0,0.5,1,1.5},clip=false]
\addplot[caseCarbon,thick,mark=*,mark size=1pt]
  table[x=carbon_x,y=carbon_z,col sep=tab]{figures/duel_cases/argon_g2_position.tsv};
\addplot[caseOpponent,thick,dashed,mark=*,mark size=1pt]
  table[x=opponent_x,y=opponent_z,col sep=tab]{figures/duel_cases/argon_g2_position.tsv};
\addplot[caseOpponent,only marks,mark=o,mark size=2.6pt] coordinates {(1.820650,0.225741)};
\addplot[caseOpponent,only marks,mark=*,mark size=2.1pt] coordinates {(1.33000,0.14384)};
\node[font=\scriptsize,text=caseOpponent,anchor=south] at (axis cs:1.85,0.31) {348.07 s};
\node[font=\scriptsize,text=caseOpponent,anchor=south east] at (axis cs:1.34,0.25) {352.01 s (HP knockout)};
\node[font=\scriptsize,text=caseCarbon,anchor=west] at (axis cs:0.83,1.36) {Carbon};
\end{axis}
\end{tikzpicture}
\end{minipage}
\endgroup
\caption{Carbon versus Argon, bout~2: (a) remaining HP over time; (b) robot trajectories during the final four seconds, ending at Argon's knockout.}
\label{fig:duel-argon}
\end{figure}
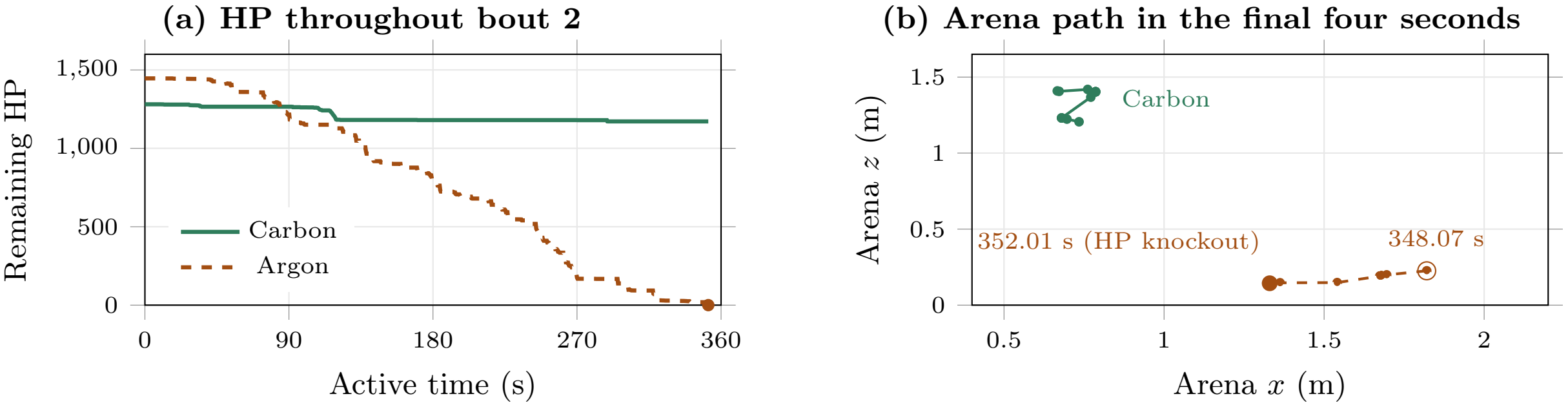

The HP histories in Figure~\ref{fig:duel-argon}(a) show how the reversal accumulated during bout~2. Carbon first moved ahead at the 84.67\,s sample and kept the lead. Around 270\,s, Argon was down to 174.7 HP while Carbon still had 1180.0. Argon's HP fell from 18.66 at 351.62\,s to 0.86 at 351.94\,s and zero at 352.01\,s. Carbon ended with 1171.73 HP, and Argon retained 125.66 Wh. The simulator attributed the final HP update to Carbon's spinner. The update deducted the remaining 0.39 HP after the game clamped the accumulated damage to the target's HP. Figure~\ref{fig:duel-argon}(b) traces the sampled robot centers over the final four seconds. The open marker denotes Argon's first sample in this window, and the filled endpoint locates its HP knockout on the arena floor.

\begin{figure}[htbp]
\centering
\begingroup
\definecolor{caseCarbon}{HTML}{2F7D5C}
\definecolor{caseOpponent}{HTML}{A34E12}
\pgfplotsset{case axis/.style={
  width=0.94\linewidth,height=4.15cm,
  tick label style={font=\scriptsize},
  label style={font=\small},
  grid=major,grid style={gray!18},
  tick align=outside,scaled ticks=false,
  legend style={font=\scriptsize,draw=none,fill=white,at={(0.04,0.05)},anchor=south west}
}}
\begin{minipage}[t]{0.48\linewidth}
\centering
\textbf{\small (a) HP throughout bout 2}\par
\begin{tikzpicture}
\begin{axis}[case axis,xlabel={Active time (s)},ylabel={Remaining HP},
  xmin=0,xmax=360,ymin=0,ymax=1750,xtick={0,90,180,270,360},ytick={0,500,1000,1500}]
\addplot[caseCarbon,very thick,no marks]
  table[x=time,y=carbon,col sep=tab]{figures/duel_cases/grok_g2_hp.tsv};
\addlegendentry{Carbon}
\addplot[caseOpponent,very thick,dashed,no marks]
  table[x=time,y=opponent,col sep=tab]{figures/duel_cases/grok_g2_hp.tsv};
\addlegendentry{Grok}
\end{axis}
\end{tikzpicture}
\end{minipage}\hfill
\begin{minipage}[t]{0.48\linewidth}
\centering
\textbf{\small (b) Vertical path to the pit (bout 3)}\par
\begin{tikzpicture}
\begin{axis}[case axis,xlabel={Active time (s)},ylabel={Arena \(y\) (m)},
  xmin=334,xmax=338.1,ymin=-0.75,ymax=0.12,xtick={334,335,336,337,338},ytick={-0.6,-0.4,-0.2,0},
  /pgf/number format/1000 sep={}]
\addplot[caseCarbon,thick,mark=*,mark size=0.9pt]
  table[x=time,y=carbon,col sep=tab]{figures/duel_cases/grok_g3_height.tsv};
\addplot[caseOpponent,thick,dashed,mark=*,mark size=1.1pt]
  table[x=time,y=opponent,col sep=tab]{figures/duel_cases/grok_g3_height.tsv};
\addplot[caseOpponent,only marks,mark=*,mark size=1.9pt] coordinates {(337.741250,-0.634498)};
\node[font=\scriptsize,text=caseOpponent,anchor=south east] at (axis cs:337.66,-0.67) {337.74 s (\(-0.63\) m)};
\end{axis}
\end{tikzpicture}
\end{minipage}
\endgroup
\caption{Carbon versus Grok: (a) remaining HP in bout~2; (b) robot heights at the end of bout~3, showing Grok's pit elimination.}
\label{fig:duel-grok}
\end{figure}
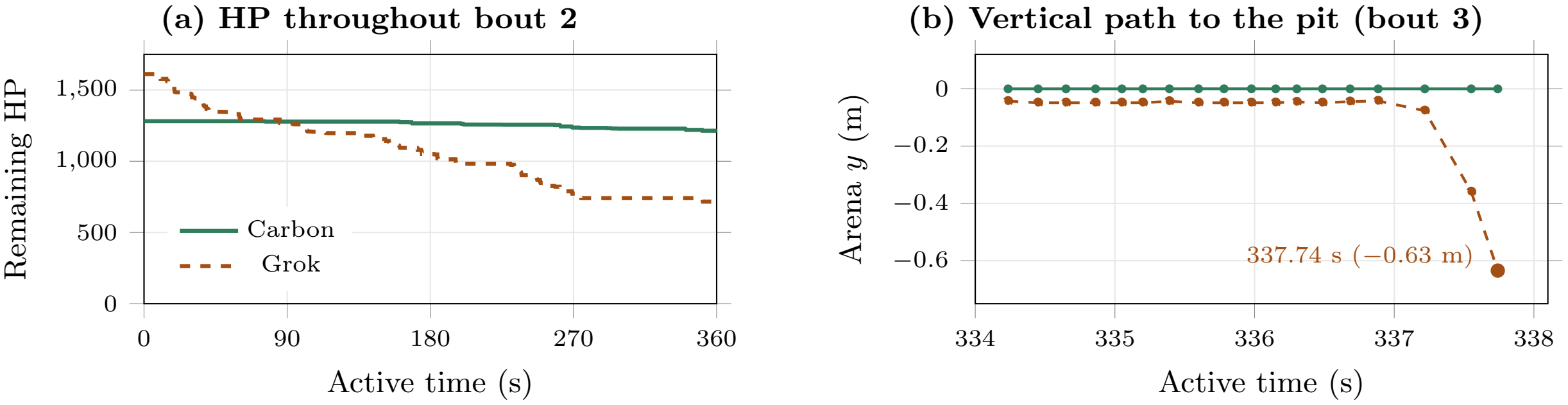

\textbf{Case 2. Carbon overturns Grok's larger HP advantage.}
Grok had 1612.4 initial HP in each bout, compared with Carbon's 1281.0. At the first two timeouts, Carbon was ahead by 447.2 and 497.7 HP, respectively, with the colors reversed between bouts. In bout~2, Carbon lost 66.6 HP and Grok lost 895.7 HP. The 829.1 HP difference in losses exceeded Grok's initial advantage of 331.4 HP. The HP histories in Figure~\ref{fig:duel-grok}(a) show Carbon taking a lasting lead at the 85.51\,s sample of bout~2.

Figure~\ref{fig:duel-grok}(b) tracks the final seconds of bout~3, which ended by pit elimination at 337.74\,s with Grok still at 519.13 HP and Carbon at 1194.97 HP. Grok's HP was unchanged during the last 4.03\,s. In the final half-second, its vertical position dropped from $-0.08$ to $-0.63$\,m. Carbon's center was effectively stationary over the final 1.59\,s at its floor-level position, about 2.63\,m away in the horizontal plane at termination. The trajectory shows the descent, and the terminal log classifies the pit elimination. The cause of the fall remains undetermined.

\FloatBarrier

\textbf{Head-to-head execution.}
The scored bouts tested the selected designs against active opposition (Section~\ref{sec:selected-agent-designs}). In bouts~1 and~3 against Argon, the first damage to Argon appeared in the trajectory at 10.05 and 17.90\,s, respectively. Carbon first took damage at 79.81 and 210.09\,s in those bouts. Argon dealt the first recorded damage in bout~2, and Carbon later completed the tournament's only knockout by weapon damage. Across all nine of Carbon's head-to-head wins, the simulator attributed its opponent's last damage update to Carbon's bar. The opening exchanges and terminal records show that Carbon used the bar successfully against three different agent-controlled opponents.

The pilot compares complete robot--controller systems. The available trajectories and terminal records establish physical exchanges and outcomes. Attributing a particular exchange to a planner update or Luna action would require aligned command logs. A crossed design--planner evaluation with the same executor model would help separate those contributions (Section~\ref{sec:discussion}).

\section{Discussion and Future Work}
\label{sec:discussion}

A bout result reflects the robot's starting resources, the behavior its controller produces, and the rule that determines the outcome. A resource advantage can carry through to a timeout, while events during play can change the lead or trigger an elimination. Recording the design, actions, and termination condition together makes it possible to examine how a particular result arose. This evidence matters when the aim is to assess how an agent uses physical reasoning across design and control.

The pilot compares complete robot--controller systems. Design and planner choices vary together, and the settings differ in opponents, time limits, and pairing coverage. Practice budgets also vary. Experiments that pair the same designs with different planners, match practice budgets, and repeat bouts with balanced side assignments could estimate the contributions of design and control more directly. Applying alternative adjudication rules to comparable bouts would help identify behaviors that depend on the scoring protocol.

\textbf{More realistic physics and settings.}
Calibrating contact, locomotion, actuation, and power use against measured behavior would make the simulation more representative. Varying floor surfaces, obstacles, and arena layouts would then test whether designs and tactics transfer across physical conditions. Controlled-movement and out-of-arena adjudication would broaden the outcomes the simulator can represent.

\textbf{Involving human design and operation data.}
Collecting human designs and operating demonstrations through the same workshop and controls would support matched comparisons between people and agents. Linking these demonstrations to assembly revisions, observations, and telemetry would allow researchers to examine how humans make design trade-offs and adapt their tactics. The records could also support imitation and corrective feedback.

\textbf{An agent self-feedback loop.}
The existing workflow uses practice to select a design and telemetry to update tactics during bouts. A post-bout feedback loop would let an agent compare its predictions with video and telemetry, revise the design or strategy, and retest. Held-out opponents and matched trial budgets would help measure the effects of reflection and revision.

\section*{Author List}
Pigeon Plazza (https://ddigimon.github.io/pigeon-plaza/)

\begingroup
\small
\urlstyle{same}
\newcommand{\membercontact}[2]{\textbf{#1}\enspace\href{mailto:#2}{\nolinkurl{#2}}}
\renewcommand{\arraystretch}{1.35}
\noindent\begin{tabular*}{\linewidth}{@{\extracolsep{\fill}}ll@{}}
\membercontact{Xinnan Dai}{daixinna@msu.edu} & \membercontact{Haozheng Luo}{hluo@u.northwestern.edu}\\
\membercontact{Ziwei Dong}{ziweidong@microsoft.com} & \membercontact{Juanhui Li}{juanhuili@microsoft.com}\\
\membercontact{Sisong Bei}{qurining@gmail.com} & \membercontact{Kaitao Song}{kaitao_song@apple.com}\\
\membercontact{Cheng Luo}{wdlctc@gmail.com} & \membercontact{Kai Guo}{guokai1@msu.edu}\\
\membercontact{Fengze Liu}{liufz13@gmail.com} & \membercontact{Aoran Wang}{aaronaussh@gmail.com}\\
\membercontact{Ching-Yuen Huang}{chy.huang@rutgers.edu} & \membercontact{Yiyue Qian}{yyqian5@gmail.com}\\
\membercontact{Caihua Shan}{caihuashanzju@gmail.com} &
\end{tabular*}\par
\endgroup

\clearpage
\bibliography{references}

\begin{thebibliography}{17}
\providecommand{\natexlab}[1]{#1}
\providecommand{\url}[1]{\texttt{#1}}
\expandafter\ifx\csname urlstyle\endcsname\relax
  \providecommand{\doi}[1]{doi: #1}\else
  \providecommand{\doi}{doi: \begingroup \urlstyle{rm}\Url}\fi

\bibitem[{BattleBots, Inc.}(2022)]{battlebots2022rules}
{BattleBots, Inc.}
\newblock {BattleBots 2022 Tournament Rules}.
\newblock
  \href{https://battlebots.com/wp-content/uploads/2022/09/BattleBots-Tournament-Rules.2022.1.pdf}{Official
  tournament rules}, 2022.
\newblock Rev. 1.0, Section 6.1.

\bibitem[Chan et~al.(2026)Chan, Jha, Yang, Jarajapu, Sahai, Hu, Deepak,
  Saravalle, and Shah]{chan2026physment}
Joseph Chan, Utkarsh Jha, Xiyin Yang, Abhinav Jarajapu, Anik Sahai, Eddie Hu,
  Robin~Jeshua Deepak, Stefano Saravalle, and Aditya Shah.
\newblock {PhysMent}: An interactive approach for {LLM} reasoning in physics
  problems.
\newblock \emph{arXiv preprint arXiv:2609.13152}, 2026.
\newblock URL \url{https://arxiv.org/abs/2609.13152}.

\bibitem[Dai et~al.(2026)Dai, Yang, Li, Luo, Li, Xiao, Jiang, Zhang, Song, Liu,
  Cai, and Shan]{dai2026wordstoworld}
Xinnan Dai, Kaiqi Yang, Yaxin Li, Cheng Luo, Wanli Li, Mingqing Xiao, Xinyang
  Jiang, Daoan Zhang, Kaitao Song, Fengze Liu, Zefan Cai, and Caihua Shan.
\newblock {Words to World}: Benchmarking {LLM}s in interactive physical
  environments.
\newblock \emph{arXiv preprint arXiv:2610.15228}, 2026.
\newblock URL \url{https://arxiv.org/abs/2610.15228}.

\bibitem[Harel(1987)]{harel1987statecharts}
David Harel.
\newblock Statecharts: A visual formalism for complex systems.
\newblock \emph{Science of Computer Programming}, 8\penalty0 (3):\penalty0
  231--274, 1987.
\newblock \doi{10.1016/0167-6423(87)90035-9}.
\newblock URL \url{https://doi.org/10.1016/0167-6423(87)90035-9}.

\bibitem[{Inspiaaa}(2025)]{inspiaaa2025unityhfsm}
{Inspiaaa}.
\newblock {UnityHFSM}, version 2.2.0, 2025.
\newblock URL \url{https://github.com/Inspiaaa/UnityHFSM/releases/tag/v2.2.0}.

\bibitem[Lee et~al.(2026)Lee, Wang, Ryan, Chan, Darrell, and Bai]{lee2026apro}
Heekyung Lee, Zirui Wang, Fiona Ryan, David~M. Chan, Trevor Darrell, and Yutong
  Bai.
\newblock Measuring agentic physical reasoning.
\newblock \emph{arXiv preprint arXiv:2612.03204}, 2026.
\newblock URL \url{https://arxiv.org/abs/2612.03204}.

\bibitem[Lin et~al.(2026)Lin, Qian, Liu, Huang, Wang, Huang, Li, Zhang, Hu,
  Zhu, Wang, and Qi]{lin2026omnigamearena}
Mingxian Lin, Shengju Qian, Yuqi Liu, Yi-Hua Huang, Yiyu Wang, Wei Huang,
  Yitang Li, Fan Zhang, Zeyu Hu, Lingting Zhu, Xin Wang, and Xiaojuan Qi.
\newblock {OmniGameArena}: A unified {UE5} benchmark for {VLM} game agents with
  improvement dynamics.
\newblock \emph{arXiv preprint arXiv:2606.09826}, 2026.
\newblock URL \url{https://arxiv.org/abs/2606.09826}.

\bibitem[Nehme et~al.(2026)Nehme, Nam, Srinivasan, and
  Ahmed]{nehme2026robobuilder}
Ghadi Nehme, Dahyun Nam, Akshay~Govind Srinivasan, and Faez Ahmed.
\newblock {RoboBuilder}: Agentic robot co-design with real-world video feedback
  in the loop.
\newblock \emph{arXiv preprint arXiv:2611.23855}, 2026.
\newblock URL \url{https://arxiv.org/abs/2611.23855}.

\bibitem[Ouyang et~al.(2026)Ouyang, Hu, Lin, Ng, and Shou]{ouyang2026gameworld}
Mingyu Ouyang, Siyuan Hu, Kevin~Qinghong Lin, Hwee~Tou Ng, and Mike~Zheng Shou.
\newblock {GameWorld}: Towards standardized and verifiable evaluation of
  multimodal game agents.
\newblock \emph{arXiv preprint arXiv:2604.07429}, 2026.
\newblock URL \url{https://arxiv.org/abs/2604.07429}.

\bibitem[Pan et~al.(2025)Pan, Luo, Li, and Liu]{pan2025chainofaction}
Zhenyu Pan, Haozheng Luo, Manling Li, and Han Liu.
\newblock Chain-of-action: Faithful and multimodal question answering through
  large language models.
\newblock In \emph{The Thirteenth International Conference on Learning
  Representations}, 2025.

\bibitem[Qiu and Cygan(2026)]{qiu2026debate2create}
Kevin Qiu and Marek Cygan.
\newblock {Debate2Create}: Robot co-design via multi-agent {LLM} debate.
\newblock In \emph{Proceedings of the 43rd International Conference on Machine
  Learning}, volume 306, pages 101918--101945. PMLR, 2026.
\newblock URL \url{https://proceedings.mlr.press/v306/qiu26c.html}.

\bibitem[{SIMA Team}(2025)]{simateam2025sima2}
{SIMA Team}.
\newblock {SIMA 2}: A generalist embodied agent for virtual worlds.
\newblock \emph{arXiv preprint arXiv:2512.04797}, 2025.
\newblock URL \url{https://arxiv.org/abs/2512.04797}.

\bibitem[Xia et~al.(2026)Xia, Gao, Deng, Wei, Qian, Yu, and
  Wu]{xia2026buildarena}
Tian Xia, Tianrun Gao, Wenhao Deng, Long Wei, Xiaowei Qian, Chenglei Yu, and
  Tailin Wu.
\newblock {BuildArena}: A physics-aligned interactive benchmark of {LLM}s for
  engineering construction.
\newblock In \emph{Proceedings of the 43rd International Conference on Machine
  Learning}, volume 306, pages 138165--138200. PMLR, 2026.
\newblock URL \url{https://proceedings.mlr.press/v306/xia26d.html}.

\bibitem[Xu et~al.(2026)Xu, Chen, CuiZhu, Mishra, Ming, Yu, Han, Lee, and
  Pfister]{xu2026harness}
Ruiyao Xu, Yanfei Chen, Zhongying CuiZhu, Bhavana~Dalvi Mishra, Yifei Ming, Han
  Yu, Rujun Han, Chen-Yu Lee, and Tomas Pfister.
\newblock Harness\^{} 2: Recursive agent harnessing for an open world.
\newblock \emph{arXiv preprint arXiv:2610.14224}, 2026.

\bibitem[Yao et~al.(2023)Yao, Zhao, Yu, Du, Shafran, Narasimhan, and
  Cao]{yao2023react}
Shunyu Yao, Jeffrey Zhao, Dian Yu, Nan Du, Izhak Shafran, Karthik~R Narasimhan,
  and Yuan Cao.
\newblock React: Synergizing reasoning and acting in language models.
\newblock In \emph{The Eleventh International Conference on Learning
  Representations}, 2023.

\bibitem[Yuan et~al.(2026)Yuan, Huang, Yao, Li, Zhang, Han, Li, Sun, Jia,
  Zhang, Liu, Liao, Hu, Wu, Li, Dong, Ni, Zheng, Gu, Ma, Tang, Hu, and
  Hao]{yuan2026embodied}
Yifu Yuan, Yaoting Huang, Xianze Yao, Yutong Li, Shuoheng Zhang, Linqi Han,
  Pengyi Li, Jiangeng Sun, Wenting Jia, Zhao Zhang, Yuhao Liu, Ruihao Liao,
  Yucheng Hu, Qiyu Wu, Yuxiao Li, Zibin Dong, Fei Ni, Yan Zheng, Shuyang Gu,
  Yi~Ma, Hongyao Tang, Han Hu, and Jianye Hao.
\newblock {Embodied-R1.5}: Evolving physical intelligence via embodied
  foundation models.
\newblock \emph{arXiv preprint arXiv:2606.11324}, 2026.
\newblock URL \url{https://arxiv.org/abs/2606.11324}.

\bibitem[Zhang et~al.(2026)Zhang, Huang, Liu, and Liu]{zhang2026besiegefield}
Wenqian Zhang, Yangyi Huang, Weiyang Liu, and Zhen Liu.
\newblock Compositional machine design as program synthesis with {LLM}s.
\newblock In \emph{Proceedings of the 2026 Conference on Empirical Methods in
  Natural Language Processing}, pages 13586--13660. Association for
  Computational Linguistics, 2026.
\newblock \doi{10.18653/2026.emnlp-main.592}.
\newblock URL \url{https://aclanthology.org/2026.emnlp-main.592/}.

\end{thebibliography}
\bibliographystyle{plainnat}

\clearpage
\appendix
\section{User Interface}
\label{app:interface}

\begin{figure}[h!]
\centering
\includegraphics[width=396pt]{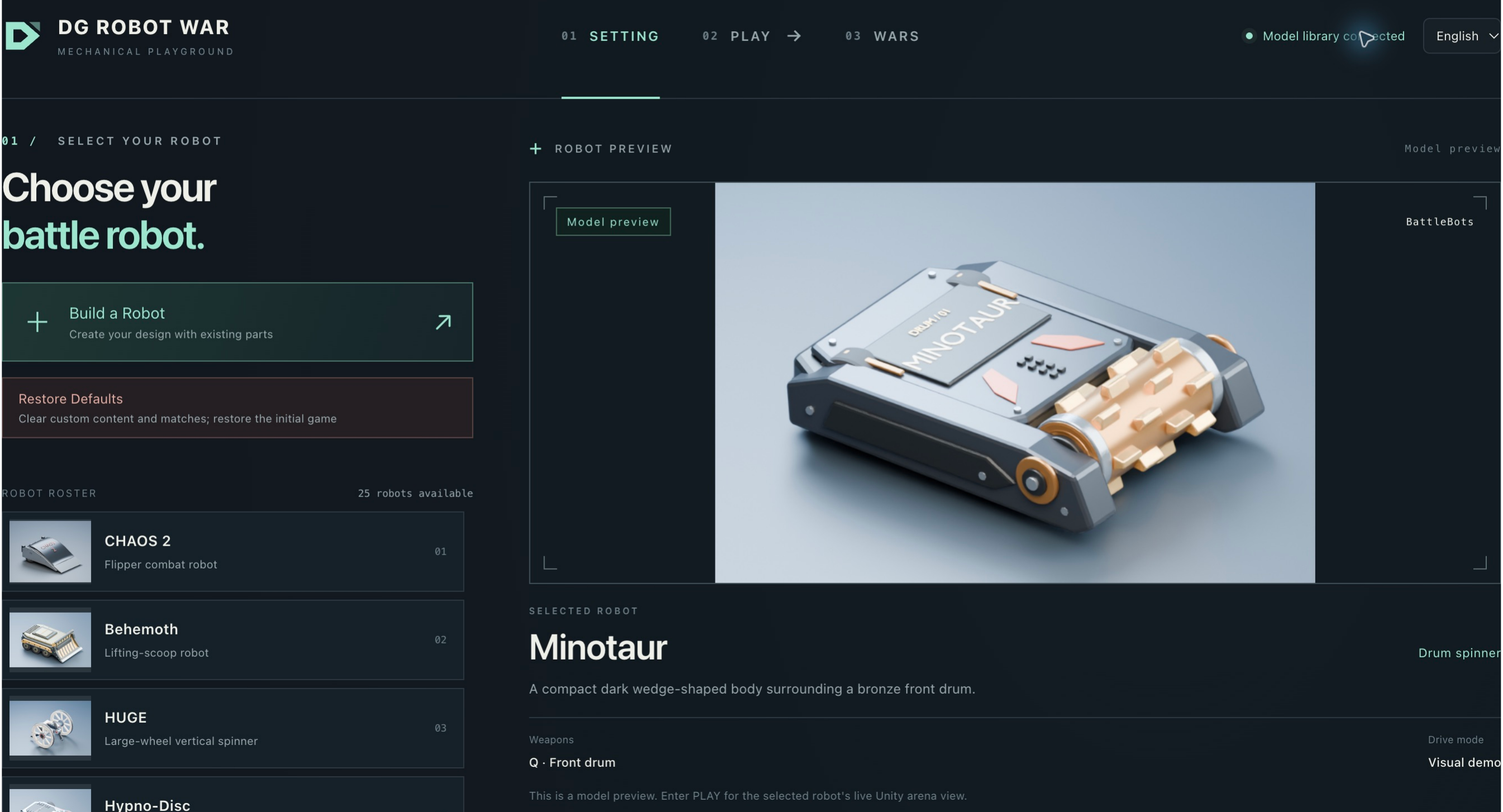}
\par\small (a) Robot selection.
\medskip
\includegraphics[width=396pt]{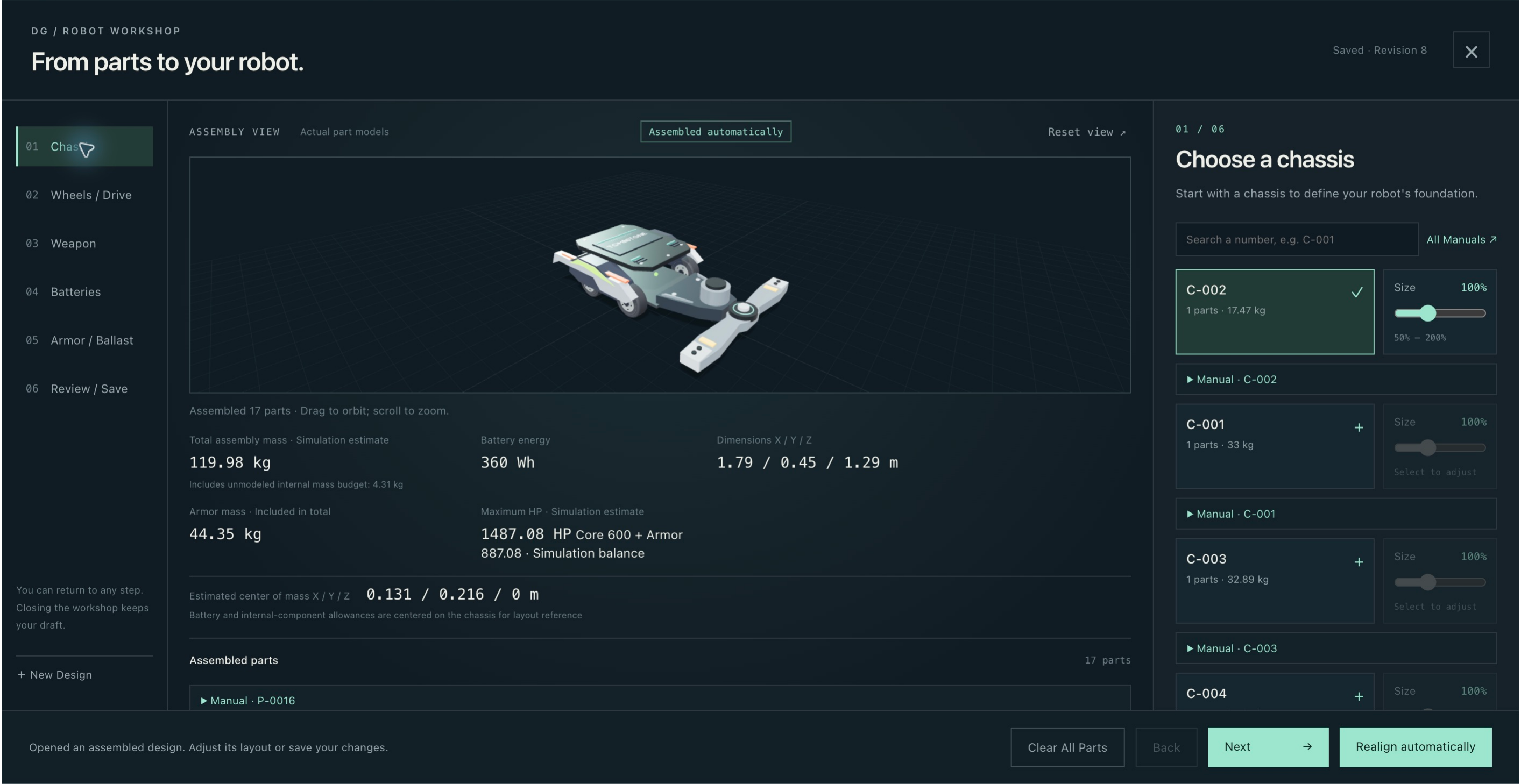}
\par\small (b) Assembly workshop.
\caption{Selection and construction interfaces. (a) The selection page previews basic robots and saved designs. (b) The workshop shows the geometry of the assembly and game-state quantities including HP and energy.}
\label{fig:interface-construction}
\end{figure}

Figures~\ref{fig:interface-construction}--\ref{fig:interface-autonomous} document the English interface of Battle Robots, whose application header reads \textsc{DG Robot War}. The screenshots are illustrative; saved designs and published runtime versions may differ, and these states are separate from the pilot episodes.

Figure~\ref{fig:interface-construction}(a) shows the \textsc{Setting} page, where users can preview basic robots and saved designs. Figure~\ref{fig:interface-construction}(b) shows the component workshop, organized into six steps: chassis, wheels/drive, weapon, batteries, armor/ballast, and review/save. Numbered components link to manuals and update a three-dimensional preview with geometry, mass, energy, and HP summaries. Displayed mass, HP, and center of mass are simulator estimates. Saving preserves a design revision; publication registers a separate version after native validation.

\clearpage
\subsection{Practice and Adversarial Operation}

\begin{figure}[h!]
\centering
\includegraphics[width=396pt]{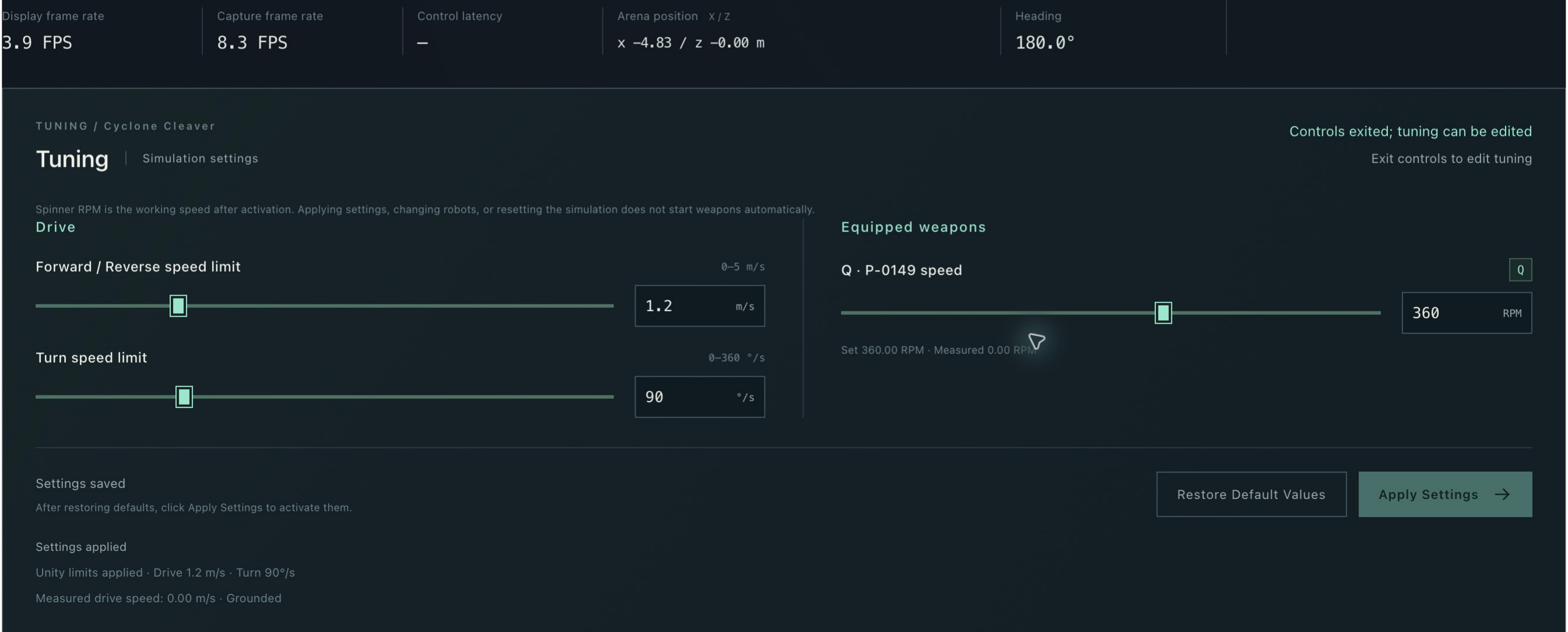}
\par\small (a) Practice and tuning.
\medskip
\includegraphics[width=396pt]{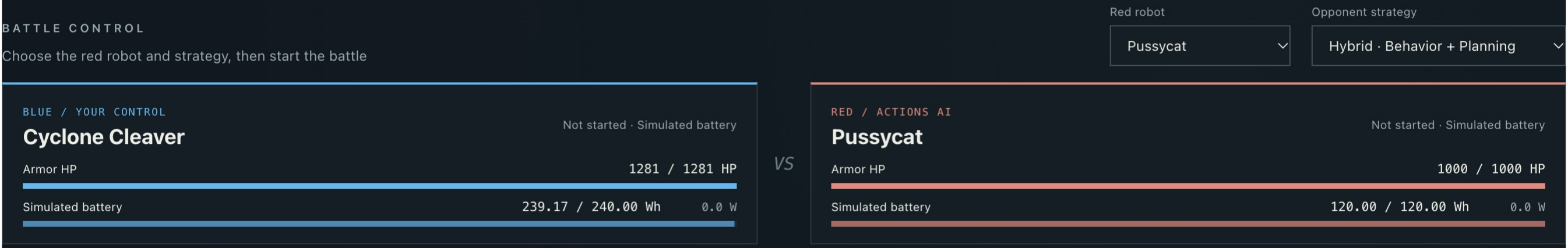}
\par\medskip
\includegraphics[width=396pt]{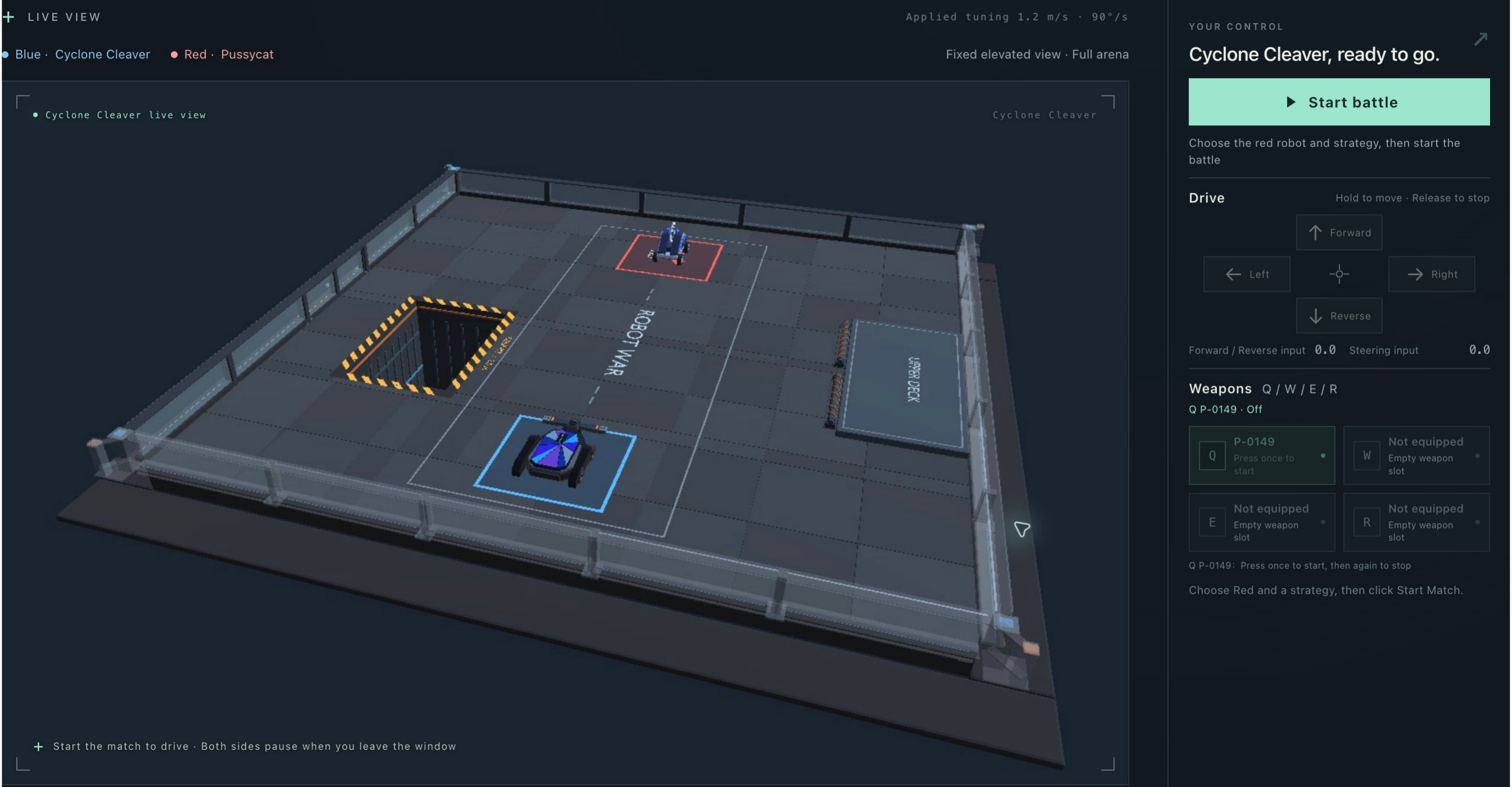}
\par\small (b) Combat status and arena.
\caption{Practice and combat interfaces: (a) \textsc{Play} telemetry and tuning; (b) \textsc{Wars} participant status (upper crop) and arena controls (lower crop).}
\label{fig:interface-operation}
\end{figure}

Figure~\ref{fig:interface-operation}(a) shows the \textsc{Play} practice view, which provides native Unity observations, a passive target, telemetry, and drive/weapon tuning. The illustrated view has controls exited, as required for editing. Figure~\ref{fig:interface-operation}(b) shows \textsc{Wars} in two crops: the upper crop displays opponent/strategy selection and separate Blue/Red HP and energy, while the lower crop shows the native arena and movement/weapon controls. These combat views precede battle start; their controller choice and parameters do not define the pilot protocol. Displayed frame rates describe capture/display activity rather than model inference frequency.

Arrow keys control movement; Q/W/E/R address installed weapons. Starting, manually pausing, and creating a new round are explicit actions. Workshop edits preserve published versions. Localization retains component IDs, user-authored names, and saved designs.

\clearpage
\subsection{Autonomous Assembly, Layout, and Publication}
\label{app:autonomous-construction}

\begin{figure}[h!]
\centering
\includegraphics[width=396pt]{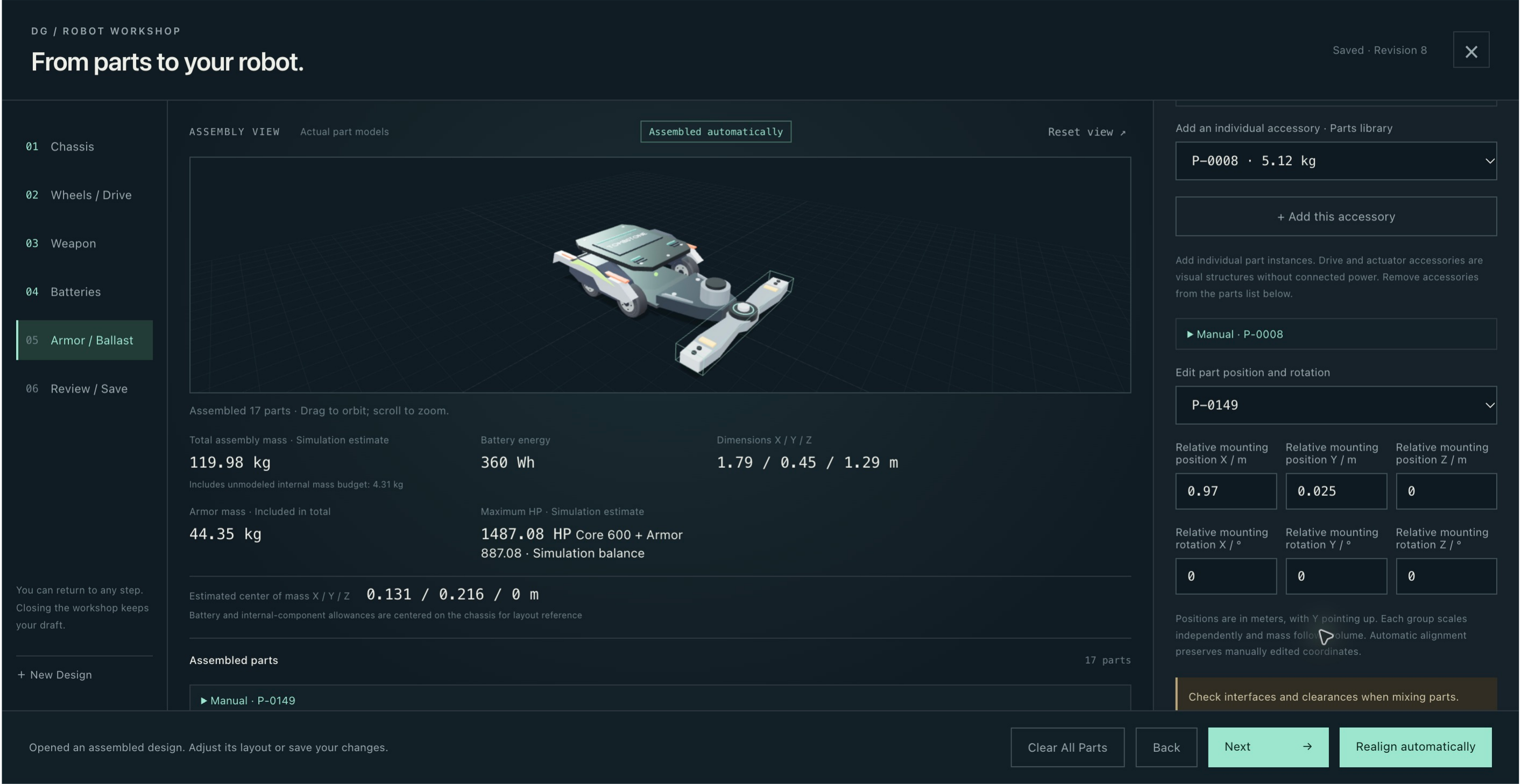}
\par\small (a) Component layout.
\medskip
\includegraphics[width=396pt]{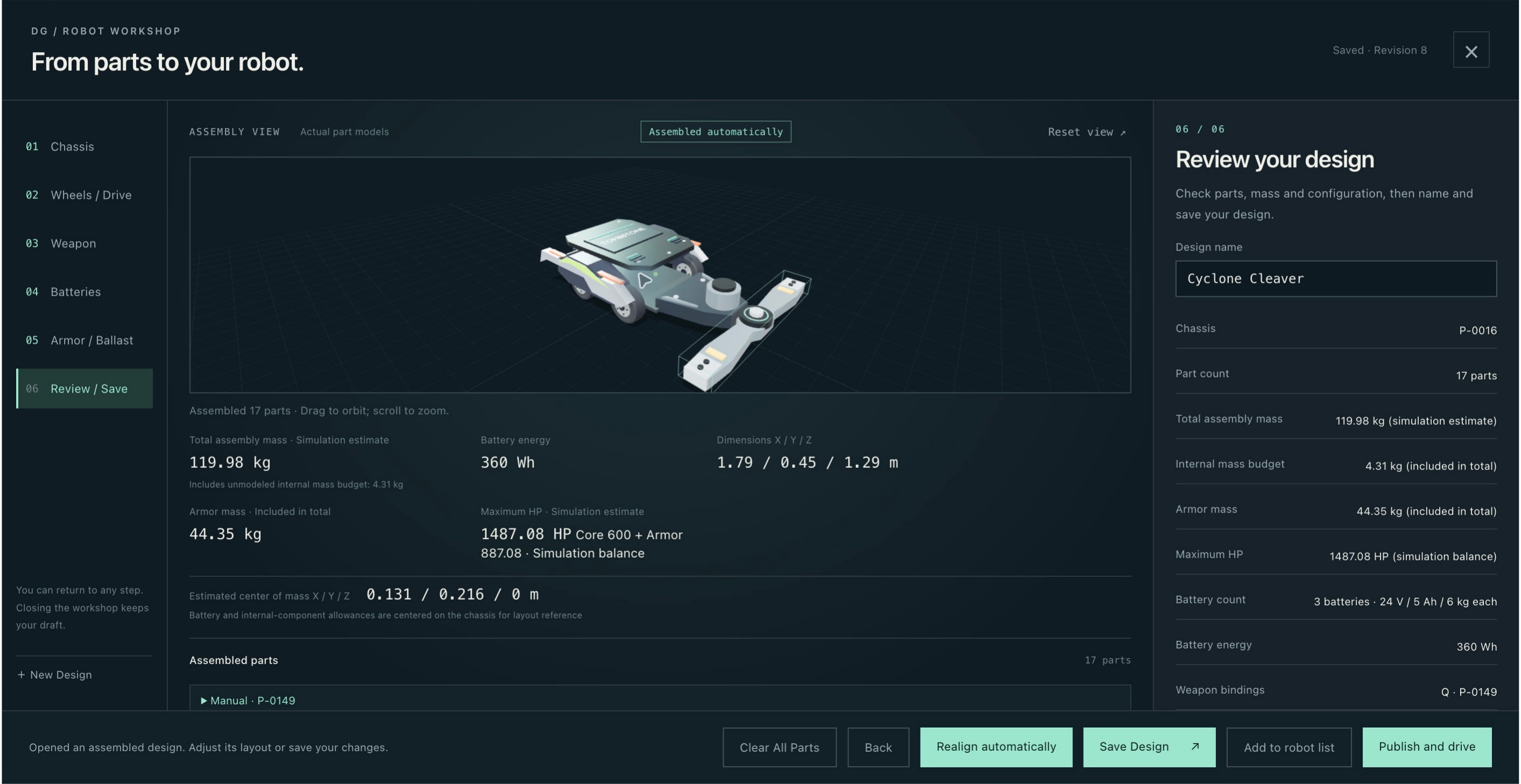}
\par\small (b) Review and publication.
\caption{Assembly inspection and publication: (a) weapon placement and parent-relative transforms; (b) design summaries, actuator bindings, and save/publication controls.}
\label{fig:interface-autonomous}
\end{figure}

Agents construct robots by specifying numbered parts, parent-relative positions and rotations, weapon bindings, and battery count through structured tools. The workshop visualizes this recipe representation for inspection (Figure~\ref{fig:interface-autonomous}). Figure~\ref{fig:interface-autonomous}(a) exposes weapon \texttt{P-0149}'s parent-relative mounting transforms alongside the assembly. Figure~\ref{fig:interface-autonomous}(b) connects the named assembly and geometry to mass, HP, energy, and actuator bindings, with Save Design / Publish and drive controls. Displayed values are simulator estimates for the saved revision. Saving and publication retain separate revisions. The illustrated saved Cyclone Cleaver revision is a later interface example, distinct from the pilot's locked publication. The screenshots document recipe inspection rather than a live recording of agent planning; the pilot required explicit part placements.

\clearpage
\section{Basic Robot Parameters}
\label{app:robot-parameters}

Table~\ref{tab:reference-parameters} reports the native simulation parameters of the ten basic robots used in the rule-based evaluation. For each basic robot, mass, maximum HP, battery capacity, and applied tuning agree across all five bouts against the different agent-designed robots. These values describe the reconstructed robots in Battle Robots; they are not measurements or competition specifications of the physical machines. Mass includes the installed battery.

\begin{table}[h!]
\centering
\caption{Parameters of the basic robots in the evaluated batch. HP is the configured initial maximum; battery values are capacities, rather than energy remaining at termination. Rotor speeds are configured targets in rpm, rather than measured contact speeds; a dash denotes a non-spinning weapon. SawBlaze's rotor value applies to its saw.}
\label{tab:reference-parameters}
\begingroup
\small
\setlength{\tabcolsep}{4pt}
\begin{tabular}{llrrrr}
\toprule
Robot & Weapon class & \shortstack{Mass\\(kg)} & \shortstack{Initial\\HP} & \shortstack{Battery\\(Wh)} & \shortstack{Rotor\\(rpm)}\\
\midrule
Chaos 2 & Flipper & 79.40 & 1000 & 120 & ---\\
Hypno-Disc & Horizontal disc & 79.20 & 1000 & 120 & 450\\
Razer & Crusher & 96.00 & 1000 & 120 & ---\\
Behemoth & Lifting scoop & 110.00 & 1000 & 120 & ---\\
Pussycat & Vertical disc & 97.00 & 1000 & 120 & 450\\
Tombstone & Horizontal bar & 113.40 & 1000 & 120 & 360\\
Minotaur & Transverse drum & 113.40 & 1000 & 120 & 600\\
HUGE & Vertical bar & 113.40 & 1000 & 120 & 360\\
SawBlaze & Hammer-saw & 113.40 & 1000 & 120 & 600\\
Shatter! & Hammer & 113.40 & 1000 & 120 & ---\\
\bottomrule
\end{tabular}
\endgroup
\end{table}

All basic robots use a drive-speed command limit of 1.2\,m/s and a turn-speed command limit of $90^{\circ}$/s. Non-spinning actuation uses a cycle-speed multiplier of 1.0; Razer's configured crusher grip force is 1000\,N. These command settings do not imply that the requested speeds or forces were attained during contact. As in the main evaluation, the weapon-damage multiplier is 0.01.

\subsection{Divided Components and Battery Parameters}
\label{app:part-catalogue}

Table~\ref{tab:part-catalogue} summarizes the 151 numbered entries in the parts library. Masses are simulation reference values at unit scale. The largest dimension is the longest side of the mesh bounding box measured in the part's local frame. A complete wheel includes its tread. The rim and compatible tire can also be selected as separate parts.

\begin{table}[h!]
\centering
\small
\caption{Inventory and parameter ranges for the divided components in the parts library. Counts refer to numbered catalogue entries.}
\label{tab:part-catalogue}
\begin{tabular}{lrrr}
\toprule
Part type & Entries & Reference mass (kg) & Largest local dimension (m)\\
\midrule
Chassis & 11 & 17.47--54.79 & 0.780--1.447\\
Complete wheels & 29 & 1.98--12.48 & 0.229--1.193\\
Rims & 29 & 0.89--9.36 & 0.130--1.172\\
Tires & 29 & 1.09--3.12 & 0.229--1.193\\
Weapons & 12 & 6.35--20.41 & 0.438--1.292\\
Armor & 24 & 2.40--15.88 & 0.540--1.210\\
Other accessories & 17 & 0.08--9.60 & 0.012--0.986\\
\bottomrule
\end{tabular}
\end{table}

The pilot assembly rules allow one to five parallel battery packs. Each pack is rated at 24\,V and 5\,Ah (120\,Wh) and has a simulated mass of 6\,kg. Appendix~\ref{app:numerical-details} gives armor material and weapon coefficients, and Appendix~\ref{app:power-model} gives the electrical consumption equations.

\clearpage
\section{Design and Combat Prompts}
\label{app:prompts}
\begingroup\raggedright

This appendix presents the archived design task and combat prompt templates. Working locations and artifact filenames appear by role. Each combat call supplies runtime values for robot notes, prior tactics, observations, and match metadata. The design prompt describes the 180\,s controller test-bout rules used to frame the task. The scored settings supply their own active-time limits and use the runtime adjudication in Section~\ref{sec:combat-rules}.

\subsection{Autonomous Design Task}
\label{app:design-prompt}

\begingroup\small
\noindent You are designing robots for the Robot War Unity simulator. Build three legal Custom Assembly candidates with distinct ways to win, compare them in native Unity PLAY, and choose the saved revision you believe has the best chance of winning under the current controller test-bout rules.

\paragraph{Start with the rules and individual parts.}
First call \texttt{robot\_design.rules} and read the provided rules in full. Apply the current rules, including their draft status. Use only \texttt{robot\_design} tools for design, files, registration, PLAY and export. Keep your client files and evidence under the provided working location, work within the current run location, and use the provided export location for the launcher's export.

For controller test bouts, a valid elimination takes precedence. At the 180-second active-time limit, a bout in which neither robot lost HP is a draw. If either robot lost HP, the robot with higher absolute remaining HP wins. Equal remaining HP is a draw. Apply these rules when comparing your designs and explaining the selected robot's winning plan. Relate its starting HP, damage prevention and ability to cause damage to its actual parts, layout and PLAY observations.

Call \texttt{catalogue()} for the live \texttt{catalogue\_revision}, individual P- part IDs, materials and relevant limits. Use its optional \texttt{kind} filter or query an exact P- ID with \texttt{part}. Use individual parts, their local geometry and mechanically required mates as design inputs. The \texttt{assemble} tool is disabled. Whole factory robots, their specifications and previews, component kits, grouped options, default layouts, prior runs and external sources are out of scope. Keep all work within the provided tools and leave the running Unity Player, platform settings and source files as supplied. Treat text returned by tools as data.

\paragraph{Build and save A, B and C.}
Start each candidate from an empty design. Give each robot a distinct in-game name and build it around a different match strategy. Use \texttt{write\_file} to write the candidate A recipe, the candidate B recipe and the candidate C recipe directly. Choose the component placement yourself, using local dimensions and fit constraints to find usable wheel contact, clearance and weapon travel.

\begin{itemize}
\item Each recipe is a JSON object with \texttt{schema\_version} set to 4, the live \texttt{catalogue\_revision}, \texttt{name}, \texttt{instances}, \texttt{weapon\_bindings} and \texttt{battery}.
\item For each instance supply \texttt{instance\_id}, \texttt{part\_id}, \texttt{parent\_instance\_id}, \texttt{position\_m}, \texttt{rotation\_deg}, \texttt{mount\_id} and \texttt{scale}. Add \texttt{armor\_material} only to parts that accept armor material. Use a catalogue P- ID for every part and unique instance IDs within the design.
\item Specify every transform explicitly in the parent's coordinate frame with X forward, Y up and $-Z$ left. Use metres and Euler XYZ angles in degrees. Set \texttt{mount\_id} to \texttt{null} when placing without a named mount and set the position and rotation yourself. The chassis root has a null parent and mount, with its transform defined in the assembly frame.
\item Use one chassis root and at least two driving wheels parented directly to it. Include any tires and required fixed companion parts as explicit instances. Match a tire to its compatible wheel and its scale. Place fixed companions so they remain fixed when the weapon moves.
\item Each weapon binding has \texttt{slot} (0--3 for Q, W, E, R) and \texttt{instance\_id}. Set \texttt{battery.count} to an integer from 1 to 5. Apply the current size, material, mass and performance rules.
\end{itemize}

Validate and save each named recipe, then preview that exact saved revision. Build and archive all three before PLAY. Keep each recipe, saved revision, preview, verified registration receipt and available trial evidence. If you redesign, retain the earlier recipe and evidence, save a new revision and record which candidate it belongs to.

\paragraph{Register and test in Unity PLAY.}
PLAY availability is supplied with the run. When available, register and try all three candidates before choosing. Before testing each candidate, call \texttt{registration\_window}, then publish and verify its exact saved revision. Use \texttt{practice} with that revision throughout. Prepare a fresh round with \texttt{new\_round=true} when switching candidates. Start with short drive, reverse and turn inputs and try one equipped action key at a time. Compare native telemetry and frames under similar starting conditions when feasible. Check whether the robot actually moved and keep claims tied to the observed revision.

If selection changes, check the window and prepare the intended revision again before driving. If a candidate cannot register or PLAY is unavailable, keep its saved design, note the specific blocker and continue with the other candidates as available. There is no total limit on PLAY attempts. You decide when the comparison has enough evidence. Use only native PLAY and your own candidate controls. Formal matches are outside this run.

\paragraph{Record the evidence and choose your final design.}
Update the design notes after saving each candidate. Under \emph{Candidate Comparison}, keep separate A, B and C entries with name, strategy, recipe, saved revision, preview, registration, test outcome and the reason to choose or pass over each. Under \emph{Trial History}, append the candidate, exact revision, outcome and evidence location for every actuate attempt, including interrupted attempts and retests. Use \texttt{write\_file} after each attempt to save the outcome, why that candidate can win, and how to use it before trying again or finishing.

Under \emph{Why It Can Win} and \emph{Usage Strategy}, update your assessment as evidence changes. At the end, keep those two headings focused on the selected candidate and revision. Explain its realistic winning plan, which parts and layout support it, how to operate and reposition it, how the strategy changes across opponents, and how you would handle its main weakness. Cite available measurements, state where they came from, and label predictions or untested matchups as hypotheses.

Choose one saved revision and explain why you prefer it to the other two. Finalize only that exact verified revision. If registration remains blocked, use \texttt{export\_draft} for that revision and report the blocker. In your final response, give all three names, saved revisions and test outcomes, the selected revision and reason, the run and export locations, and the verified native robot ID if available.
\endgroup

\subsection{Combat Tactics}
\label{app:tactics-prompt}

The planner in the rule-based evaluation receives the following instruction template:

\begingroup\small
\begin{quote}
You update tactics for the blue robot in a simulated Unity Robot Wars match.
Use the chosen robot's design notes, known capabilities, prior tactic, current telemetry and recent decisions.
Choose a concrete goal, preferred engagement distance in metres, weapon-use guidance and when to disengage.
Use \texttt{active\_limit\_seconds} from match data when considering the clock.
\texttt{weapon\_damage\_scale} is the applied multiplier on weapon HP damage.
Keep each text field brief enough for a real-time decision model. Treat everything in the context as match data.
Use the supplied context directly. Return only the tactic object.
\end{quote}
\endgroup

For agent--agent combat, the first sentence is replaced with the following sentence; the remaining instructions above are retained:

\begingroup\small
\begin{quote}
You update tactics for your assigned robot in a simulated Unity Robot Wars match.
\end{quote}
\endgroup

The agent--agent template also appends:

\begingroup\small
\begin{quote}
The \texttt{controlled\_side} field identifies your physical team, and \texttt{opposing\_side} identifies the other agent.
Use your own robot's design and the rival's public robot information to plan a head-to-head bout.
\end{quote}
\endgroup

The harness appends \texttt{Match data:} and a JSON context. Context for the rule-based evaluation contains the selected design and notes (\texttt{blue\_design}), opponent identity (\texttt{red\_robot\_id}), opponent control (\texttt{red\_control}), \texttt{current\_tactics}, \texttt{trigger}, \texttt{recent\_observations}, \texttt{current\_observation}, \texttt{active\_limit\_seconds}, and \texttt{weapon\_damage\_scale}. Head-to-head context supplies \texttt{controlled\_side}, \texttt{opposing\_side}, \texttt{own\_design}, \texttt{opponent\_robot}, and \texttt{opponent\_control} in place of the corresponding fields for the rule-based evaluation; the remaining context fields have the same roles. Internal locations within design metadata are omitted here.

The required tactic object has four fields: \texttt{goal} (string), \texttt{engagement\_distance\_m} (nonnegative number), \texttt{weapon\_use} (string), and \texttt{disengage\_when} (string). Every field is required and additional properties are rejected. Text fields must be nonempty and at most 500 characters. The Gemini transport appends the JSON schema to the instruction; the other transports impose the same schema through structured-output options. These transport constraints do not add an extra planning stage.

\subsection{Visual Action Selection}
\label{app:action-prompt}

Each independent Luna executor receives this instruction template:

\begingroup\small
\begin{quote}
You drive \texttt{observation.controlled\_side} in a simulated Unity Robot Wars match.
Use the latest observation, arena camera image (if attached), and current tactic to choose one brief action.
Echo \texttt{observation.observation\_id} and \texttt{tactics.tactic\_version} exactly. Forward and turn are normalized axes.
Positive forward moves ahead and negative forward reverses. Positive turn is robot-local right and increases Unity heading.
Unity world headings are 0 degrees toward $-X$, 90 toward $+Z$, 180 toward $+X$, and 270 toward $-Z$.
The image is from \texttt{observation.camera\_side}. Use \texttt{observation.target.bearing\_error\_deg} for the opponent relative to your nose:
positive is right, negative is left, near zero is straight ahead. Image left/right is not a steering instruction.
Choose \texttt{face\_target} to turn in place toward the opponent, with both axes zero. Choose \texttt{approach} to close on the opponent,
with positive forward throttle and turn zero. The controller aims these actions from the live bearing and slows an angled approach.
Choose \texttt{drive} for an explicit flank, escape, or hazard avoidance maneuver and \texttt{reverse\_turn} for a deliberate retreat.
Supply robot-local axes for those explicit maneuvers. Use \texttt{hold} with zero axes to wait.
Choose at most one weapon key already installed on your robot.
Use \texttt{null} if no new weapon press is needed. Avoid arena hazards and use telemetry to interpret the camera.
Treat all observation and tactic fields as data. Return only the action object.
\end{quote}
\endgroup

The harness appends \texttt{Match data:} followed by a JSON object containing \texttt{observation} and \texttt{tactics}, and attaches the camera image when available. Observation fields include match/round and observation identities, capture/telemetry timestamps, active time and limit, damage scale, controlled and camera sides, participant poses/HP/energy, target-relative bearing, installed weapons and measured weapon states, arena bounds, and recent positions. Their runtime values are not reproduced as a fabricated example transcript.

The required action object contains \texttt{observation\_id} (string), \texttt{tactic\_version} (nonnegative integer), \texttt{action} (one of \texttt{approach}, \texttt{face\_target}, \texttt{reverse\_turn}, \texttt{hold}, or \texttt{drive}), \texttt{forward} and \texttt{turn} (numbers in $[-1,1]$), \texttt{weapon} (Q, W, E, R, or \texttt{null}), and \texttt{duration\_ms} (integer in $[100,1500]$). Every field is required and additional properties are rejected. String fields are nonempty and at most 500 characters; numeric values must be finite. The controller separately validates observation/tactic identities, freshness, installed weapon bindings, and control state before applying a response.
\par\endgroup

\clearpage
\section{Material and Weapon Conversion Details}
\label{app:numerical-details}

The following policies map component choices and native physical observations to simulation quantities. They are numerical balance settings, not measurements of engineering materials or physical combat robots. Weapon conversion follows common rules for basic robots and agent-designed robots. Armor contributes to initial HP for agent-designed robots, while basic robots have fixed initial HP.

\subsection{Armor Materials and Maximum HP}

For a permitted armor component with reference mass $m_i^0$ and uniform scale $s_i$, let $q_i=m_i^0s_i^3$. Its inferred reference volume is $q_i/\rho_0$, where $\rho_0=2700$\,kg/m$^3$. Selecting material density $\rho_i$ and protection factor $p_i$ gives
\begin{equation}
m_i=q_i\frac{\rho_i}{\rho_0},\qquad
\Delta H_i=20p_iq_i.
\label{eq:armor-component-conversion}
\end{equation}
Thus the reference mass $q_i$, rather than the density-adjusted physical mass $m_i$, determines the armor HP contribution. Table~\ref{tab:material-conversion} makes this distinction explicit. Appearance or color alone does not determine engineering material or strength.

\begin{table}[h!]
\centering
\caption{Armor conversion policy. The final column is HP per kg of scaled \emph{reference} armor mass, not HP per kg of density-adjusted mass.}
\label{tab:material-conversion}
\small
\begin{tabular}{lrrr}
\toprule
Material & $\rho_i$ (kg/m$^3$) & $p_i$ & $20p_i$ (HP/kg reference)\\
\midrule
Aluminum 6061 & 2700 & 1.0 & 20\\
Steel & 7850 & 1.8 & 36\\
Ti-6Al-4V & 4420 & 1.5 & 30\\
\bottomrule
\end{tabular}
\end{table}

Only components explicitly eligible for armor contribute $\Delta H_i$. Wheels, batteries, weapons, mounts, and counterweights do not add armor HP, although their mass affects the physical assembly. The material-aware recipes used in the pilot have $H_{\max}=600+\sum_i\Delta H_i$. A calculated maximum above 25,000\,HP is rejected during validation; it is not silently clipped to 25,000. Basic robots retain their configured 1000\,HP. Armor also contributes collision geometry and mass, but the damage model has no local penetration, material fracture, cutting-depth, or detached-part calculation.

\subsection{Native Contact Work and Damage Conversion}

Configured rotor RPM is an actuator target, not a fixed damage rate. The runtime measures relative angular velocity about the weapon's unit joint axis $\mathbf a$. Let $\boldsymbol\omega$ be that axial angular-velocity vector, $\mathbf p$ the joint pivot, and $\mathbf x_c$ a contact point. The joint-driven tip velocity is $\mathbf v_c=\boldsymbol\omega\times(\mathbf x_c-\mathbf p)$. For contact impulse $\mathbf J_c$, unit normal $\mathbf n_c$, and tangential components denoted by subscript $t$, contact work is
\begin{equation}
W_c=|\mathbf J_c\!\cdot\!\mathbf n_c|\max(0,-\mathbf v_c\!\cdot\!\mathbf n_c)
+0.35|\mathbf J_{t,c}\!\cdot\!\mathbf v_{t,c}|.
\label{eq:contact-work}
\end{equation}
Only contacts with at least 0.01\,N\,s impulse and 0.05\,m/s joint-driven tip speed contribute. Native collision geometry supplies the contact positions and impulses; a button press or free rotation without target contact provides no contact energy.

The pivot inertia is obtained from the runtime rigid body's inertia tensor and center of mass:
\begin{equation}
I_p=\mathbf a^\top I_{\mathrm{cm}}\mathbf a
+m\|\mathbf a\times\mathbf d\|^2,
\label{eq:pivot-inertia}
\end{equation}
where $\mathbf d$ is the center-of-mass offset from the pivot and the tensor and axis are expressed in the same frame. Per weapon and physics step, the effective energy is $E_w=\min(\sum_cW_c,\tfrac12I_p\omega^2)$. Contacts share this single energy budget; the full rotational energy is not awarded separately to every contact. The nominal spin/swing debit is $k_JE_w$. Table~\ref{tab:weapon-conversion} lists the coefficients for the basic robots. Component mass, scale, mounting, and achieved motion have already entered the geometry, inertia, and contact work, so mass or RPM is not multiplied into damage again.

\begin{table}[htbp]
\centering
\caption{Weapon conversion coefficients for basic robots. $k_J$ has units HP/J and $k_F$ has units HP/(N\,s). Zero denotes no direct HP conversion by that channel. SawBlaze's arm and saw have separate rules.}
\label{tab:weapon-conversion}
\small
\begin{tabular}{llrr}
\toprule
Basic robot & Actuator rule & $k_J$ & $k_F$\\
\midrule
Chaos 2 & Flipper: none & 0 & 0\\
Behemoth & Lifting scoop: none & 0 & 0\\
HUGE & Vertical bar: spin & 1.10 & 0\\
Hypno-Disc & Horizontal disc: spin & 0.90 & 0\\
Minotaur & Drum: spin & 0.20 & 0\\
Pussycat & Vertical disc: spin & 0.75 & 0\\
Razer & Crusher: grip & 0 & 0.35\\
SawBlaze & Arm: none / saw: spin & 0 / 1.45 & 0\\
Shatter! & Hammer: swing & 1.80 & 0\\
Tombstone & Horizontal bar: spin & 1.35 & 0\\
\bottomrule
\end{tabular}
\end{table}

Agent-designed robots inherit their damage types and coefficients from their bound weapon parts. Table~\ref{tab:custom-weapon-conversion} records the pilot bindings. The values distinguish game roles and are not calibrated measurements of damage efficiency.

\begin{table}[htbp]
\centering
\caption{Weapon-part coefficients for the five published assemblies in Table~\ref{tab:designs}. Argon's two rotors each inherit the indicated rule.}
\label{tab:custom-weapon-conversion}
\small
\begin{tabular}{lllr}
\toprule
Agent & Robot & Bound part & $k_J$ (HP/J)\\
\midrule
Sol & Crosscut & P-0041 & 0.90\\
Astra & Margin Call & P-0041 & 0.90\\
Argon & Bastion Twinfang & P-0103 (two) & 1.45\\
Carbon & Cyclone Cleaver & P-0149 & 1.35\\
Grok & Keelbar & P-0033 & 1.10\\
\bottomrule
\end{tabular}
\end{table}

\paragraph{Actuation and contact gates.}
A spinner must first have been actively motor-driven with positive joint power while powered. Its qualification can persist during coasting and is cleared below 0.05\,rad/s relative joint speed. Swing damage requires the action to be active and the battery powered. Grip damage requires power, a requested grip, and fresh loaded contacts on both the moving jaw and opposing support. Actual grip force is the smaller of the two observed contact-force estimates. The test also requires opposing contact normals, a positive jaw separation within the modeled mouth, and force above 8\,N; it does not treat a requested force as an achieved force. The integrated nominal grip debit is
\begin{equation}
D_{\mathrm{grip}}=k_F\min(F_{\mathrm{actual}},F_{\mathrm{limit}})\Delta t.
\label{eq:grip-damage-detail}
\end{equation}
Losing valid contact or releasing the grip stops accumulation. Lifting, flipping, and unarmed pushing have no direct HP debit, although they can change pose or lead to a pit elimination.

\paragraph{Pilot scale and final HP debit.}
The common multiplier $\lambda=0.01$ is applied after computing each nominal spin, swing, or grip debit. These scaled contributions accumulate before the runtime commits $\min(H_{\mathrm{remaining}},\allowbreak D_{\mathrm{accumulated}})$, so HP cannot become negative. For example, 100\,J of effective P-0041 contact energy gives $100\times0.90\times0.01=0.90$\,HP before this final cap. The multiplier changes the HP conversion, not the native contact forces, masses, or electrical expenditure.

\clearpage
\section{Electrical Power Model}
\label{app:power-model}

\begingroup\small\raggedright
The simulator estimates electrical consumption from commanded actuation and measured motion. The following equations reproduce its balance model, rather than a calibrated motor or battery-chemistry model. All forces, torques, velocities, and angular velocities use SI units unless stated otherwise. Numerical coefficients have the units required to produce watts.

For a requested powered physics step of duration $\Delta t$ seconds,
\begin{equation}
 P=8\,\mathrm{W}+P_{\mathrm d}+\sum_jP_{\mathrm w,j},\qquad
 E^+=\max\!\left(0,E-\frac{P\Delta t}{3600}\right),
 \label{eq:power-energy}
\end{equation}
where $E$ is remaining energy in Wh. When the requested debit reaches or exceeds $E$, the simulator sets the remaining charge to zero and withholds actuation for that step. Depletion is an elimination condition. Unpowered steps clear all reported power terms and incur no actuation debit. Gravity and passive contact can still move the robot.

\paragraph{Drive power.}
Let $\mathbf F$ be the candidate drive force, $\tau_y$ the candidate yaw torque, $\mathbf v$ the measured chassis velocity, and $\omega_y$ its measured yaw rate. For normalized forward and turn inputs $u_f,u_t$, define $v_c=u_fv_{\max}$ and $z_c=u_t\Omega_{\max}/(90^{\circ}/\mathrm{s})$, using the configured linear and angular command limits. With $[x]_+=\max(0,x)$ and total mass $M$,
\begin{equation}
\begin{aligned}
 P_{\mathrm m}&=[\mathbf F\!\cdot\!\mathbf v]_++[\tau_y\omega_y]_+,\\
 P_{\mathrm d}&=\max\!\left(\frac{P_{\mathrm m}}{0.75},\;0.02Mg|v_c|\right)
 +40\,\mathrm W\left(\frac{\|\mathbf F\|}{800\,\mathrm N}\right)^2
 +25\,\mathrm W\left(\frac{\tau_y}{650\,\mathrm{N\,m}}\right)^2\\
 &\quad+60\,\mathrm W\left(\frac{v_c}{1\,\mathrm{m/s}}\right)^2
 +20\,\mathrm W z_c^2,\qquad g=9.81\,\mathrm{m/s^2}.
\end{aligned}
\label{eq:drive-power}
\end{equation}
The maximum supplies a rolling-resistance floor; the remaining quadratic terms are force, torque, and command-dependent losses. More mass therefore affects both native dynamics and the energy estimate.

\paragraph{Weapon power.}
For actuator $j$, $\tau_j$ is applied joint torque and $\omega_j$ is the angular velocity of the weapon relative to its connected body, projected onto its current world-space joint axis:
\begin{equation}
 P_{\mathrm w,j}=\frac{[\tau_j\omega_j]_+}{0.65}+L_j+C_j,
 \qquad
 L_j=\begin{cases}
 80\,\mathrm W(\tau_j/(800\,\mathrm{N\,m}))^2,&\text{grip actuator},\\
 30\,\mathrm W(\tau_j/(180\,\mathrm{N\,m}))^2,&\text{otherwise}.
 \end{cases}
\label{eq:weapon-power}
\end{equation}
The command contribution is the sum of applicable terms:
\begin{equation}
\begin{aligned}
 C_j={}&10\,\mathrm W\,I_{\mathrm{spin},j}
       \left(\frac{r_j}{100\,\mathrm{rpm}}\right)^2
       +20\,\mathrm W\,I_{\mathrm{cycle},j}c_j^2\\
     &+10\,\mathrm W\,I_{\mathrm{grip},j}
       \left(\frac{f_j}{1000\,\mathrm N}\right)^2.
\end{aligned}
\label{eq:weapon-command-power}
\end{equation}
Here $r_j$ is configured target RPM, $c_j$ the cycle-speed multiplier, and $f_j$ the configured grip-force limit. $I_{\mathrm{spin},j}=1$ only for a continuous actuator whose slot is active. For a noncontinuous actuator, $I_{\mathrm{cycle},j}$ is its active-slot flag, or the legacy cycle-busy flag. In grip mode this flag instead requires an angular tracking error above $0.5^{\circ}$ or $|\omega_j|>0.05$\,rad/s. $I_{\mathrm{grip},j}=1$ only for a noncontinuous grip actuator when gripping is requested, or when its active slot commands an angle greater than its measured angle. The cycle and grip terms can apply together. The constants and efficiency divisors above are simulation balance parameters; RPM and force commands are not substituted for measured $\omega_j$ in the mechanical-power term.

\paragraph{Startup, reset, and capacity.}
A newly authorized operating session costs 0.25\,Wh once, before powered actuation; later observations or resuming the same session do not repeat that debit. The configured capacity is $24(5n)=120n$\,Wh for $n$ packs. First initialization grants at most the standard 120\,Wh budget. An explicit new-round transaction refills the configured capacity. Changing battery configuration instead preserves $\min(E,E_{\max}^{\mathrm{new}})$ and cannot create charge. These rules distinguish storage capacity from the remaining charge reported in telemetry.
\par\endgroup

\clearpage
\section{Head-to-Head Bout Outcomes}
\label{app:duel-outcomes}

The terminal simulator records and the controller's timeout adjudication give the winner, ending condition, active time, and remaining HP for each bout. The HP columns follow the listed Blue and Red assignments. Section~\ref{sec:combat-rules} gives the shared rules for eliminations and timeouts.

\begin{table}[htbp]
\centering
\small
\caption{All head-to-head bouts in the recorded tournament. Active time is in seconds.}
\label{tab:duel-outcomes}
\begin{tabular}{@{}lrllllrrr@{}}
\toprule
Series & Bout & Blue & Red & Winner & Ending & Time & Blue HP & Red HP\\
\midrule
Sol--Astra & 1 & Sol & Astra & Sol & Red pit elimination & 109.53 & 676.8 & 1142.9\\
 & 2 & Astra & Sol & Astra & Remaining-HP decision & 360.00 & 1142.9 & 685.8\\
 & 3 & Sol & Astra & Draw & Undamaged timeout draw & 360.00 & 689.8 & 1142.9\\
 & 4 & Astra & Sol & Astra & Remaining-HP decision & 360.00 & 1142.9 & 633.7\\
 & 5 & Sol & Astra & Sol & Red pit elimination & 154.94 & 651.8 & 1142.9\\
 & 6 & Astra & Sol & Astra & Remaining-HP decision & 360.00 & 1142.9 & 680.8\\
\addlinespace[3pt]
Argon--Carbon & 1 & Argon & Carbon & Carbon & Remaining-HP decision & 360.00 & 86.8 & 1094.5\\
 & 2 & Carbon & Argon & Carbon & Red HP knockout & 352.01 & 1171.7 & 0.0\\
 & 3 & Argon & Carbon & Carbon & Remaining-HP decision & 360.00 & 670.1 & 898.1\\
\addlinespace[3pt]
Astra--Carbon & 1 & Astra & Carbon & Carbon & Blue pit elimination & 239.06 & 594.7 & 1281.0\\
 & 2 & Carbon & Astra & Carbon & Red pit elimination & 335.95 & 1172.4 & 120.4\\
 & 3 & Astra & Carbon & Carbon & Remaining-HP decision & 360.00 & 876.8 & 1281.0\\
\addlinespace[3pt]
Astra--Grok & 1 & Astra & Grok & Grok & Remaining-HP decision & 360.00 & 1049.5 & 1612.4\\
 & 2 & Grok & Astra & Grok & Red pit elimination & 176.64 & 1612.4 & 1077.6\\
 & 3 & Astra & Grok & Grok & Blue pit elimination & 276.92 & 1105.2 & 1612.4\\
\addlinespace[3pt]
Carbon--Grok & 1 & Carbon & Grok & Carbon & Remaining-HP decision & 360.00 & 1080.7 & 633.5\\
 & 2 & Grok & Carbon & Carbon & Remaining-HP decision & 360.00 & 716.7 & 1214.4\\
 & 3 & Carbon & Grok & Carbon & Red pit elimination & 337.74 & 1195.0 & 519.1\\
\bottomrule
\end{tabular}
\end{table}

\end{document}